\documentclass{article}
\usepackage{microtype}
\usepackage{graphicx}
\usepackage{booktabs}
\usepackage[table]{xcolor}
\usepackage[hyperfootnotes=false]{hyperref}

\usepackage[preprint]{icml2027}
\hypersetup{pdfsubject={Preprint}}
\usepackage{amsmath,amssymb}
\graphicspath{{figures/}}
\usepackage{loopflash}
\begin{document}
\twocolumn[
\LoopFlashTitle{LoopFlash}{Multi-Token Self-Drafting and History Reuse}{for Looped Language Models}
\icmlsetsymbol{pkuEqual}{1\textdagger}
\icmlsetsymbol{buaaEqual}{2\textdagger}
\icmlsetsymbol{buaa}{2}
\icmlsetsymbol{hkuCorresponding}{3*}
\begin{icmlauthorlist}
\icmlauthor{Wenshuai Yao}{pkuEqual}\quad
\icmlauthor{Yuannuo Feng}{buaaEqual}\quad
\icmlauthor{Yizhe Chen}{buaa}\quad
\icmlauthor{Wenyong Zhou}{hkuCorresponding}\par
\end{icmlauthorlist}
\icmlkeywords{looped language models, speculative decoding, inference efficiency}
\vskip 29.913pt 
]
\setlength{\skip\footins}{15pt plus 1fil}
\makeatletter
\begingroup
\let\thefootnote\relax
\footnotetext{\hspace*{-1.8em}%
  {\fontsize{8}{10}\selectfont
  \makebox[\columnwidth][s]{%
    \textsuperscript{1}\kern.5pt Peking University\hfill
    \textsuperscript{2}\kern.5pt Beihang University\hfill
    \textsuperscript{3}\kern.5pt The University of Hong Kong}\\[2pt]
  \textsuperscript{\textdagger}\,Equal contribution.\quad
  \textsuperscript{*}\,Corresponding author.}\\[4pt]
  \href{https://github.com/PKU-wsyao/LoopFlash}{%
    \raisebox{-0.28em}{\includegraphics[height=1.1em]{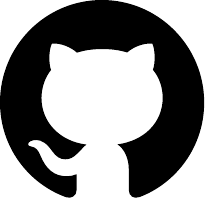}}\hspace{0.5em}%
    \textit{https://github.com/PKU-wsyao/LoopFlash}}}
\endgroup
\icml@noticeprintedtrue
\makeatother
\begin{abstract}
Looped Transformers increase effective depth by applying the same layers repeatedly to each token. A prediction from an early loop lets the model start processing the next token while later loops finish the current one. Predicting several tokens at once could hide more decoding latency, but an early error invalidates every subsequent prediction along the same path.
We introduce \textbf{LoopFlash}, a self-speculative decoder that applies trained low-rank adapters only at temporary noise positions, enabling the target model's own shallow loops to predict multiple future tokens in parallel. When a suffix repeats, LoopFlash instead copies its earlier continuation from the request history. The frozen target verifies both types of draft at full depth.
On \mbox{Ouro-1.4B}, when no history match is found, our shallow drafter correctly predicts an average of 4.56 consecutive tokens beyond the first prediction, out of seven additional tokens.
Across five models and five benchmarks, LoopFlash achieves geometric mean speedups of $5.56$--$13.24\times$ over greedy autoregression and $2.03$--$2.51\times$ over dual-proposal LoopSpec.
\end{abstract}

\section{Introduction}
Looped Transformers use repeated passes through a shared stack of layers to increase their effective depth without adding parameters \citep{huginn,ouro,raven}. This parameter efficiency comes at a cost during generation. In standard autoregressive decoding, the model must complete all loops for the current token before starting the next. Each additional loop therefore increases the wait between tokens.

\begin{figure}[!t]
\centering
\includegraphics[width=\columnwidth]{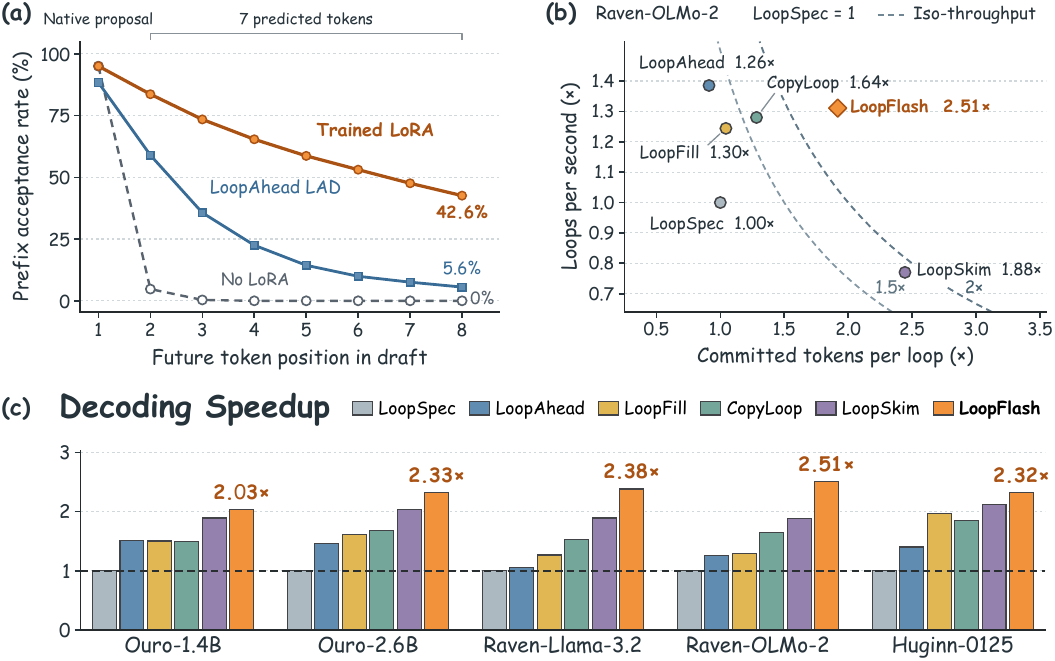}
\caption{\textbf{(a)}~Prefix acceptance on \mbox{Ouro-1.4B}. \textbf{(b)}~Speedup factors on \mbox{Raven-OLMo-2}. \textbf{(c)}~Geometric mean speedup over \mbox{LoopSpec}.}
\label{fig:teaser}
\end{figure}

\pagebreak[4]
LoopSpec \citep{loopspec} exploits weight sharing to process tokens at different depths in the same batch. A prediction from an early loop lets the model start processing the next token before it finishes the current one. Because each step extends a draft by only one token, the pipeline can output at most one token per step even with perfect predictions.

To overcome this limitation, we first explore whether a looped Transformer can predict multiple future tokens in parallel. We ask \mbox{Ouro-1.4B} to predict the next eight tokens after its first two loops. Without further training, the model correctly predicts the first token in 95.0\% of cases, but the first two tokens in only 4.8\% (Figure~\ref{fig:teaser}(a)). The verifier can accept only the tokens before the first error in a draft, even if later predictions match the target.

LoopAhead \citep{loopahead} trains a separate lookahead drafter (LAD) to predict several future tokens in parallel. LAD improves accuracy on short prefixes, but agreement with the target still drops sharply as the prefix grows (Figure~\ref{fig:teaser}(a)). This leaves an important question: \emph{How can we turn longer parallel drafts into longer \mbox{accepted prefixes?}}

Two observations motivate our answer. First, in self-speculative decoding, the prediction after the final loop determines whether the model accepts a proposed token. Since all loops share weights, we can teach the earlier loops to anticipate these decisions. With low-rank adaptation (LoRA), the shallow loops produce longer correct prefixes than LAD (Figure~\ref{fig:teaser}(a)).

Second, when the model repeats a phrase from the prompt or its own response, the next few tokens often repeat as well. We can reuse the earlier continuation as a draft \citep{copyloop,loopfill}.

Guided by these observations, we introduce \textbf{LoopFlash}, a decoder that combines multi-token self-drafting with history reuse. LoopFlash first searches for the current suffix in the request history. On a match, the copied tokens start their first loop alongside the current token. On a miss, the model uses its shallow loops to draft several tokens in parallel, applying LoRA \citep{lora} only at temporary positions. Both routes feed the same candidate tree for full-depth verification. Our contributions are as follows:
\begin{itemize}
\item We propose LoopFlash, a self-speculative decoder that enables looped language models to draft multiple future tokens in parallel using their own shallow loops. LoopFlash integrates learned self-drafting and history reuse into a unified verification pipeline.
\item We analyze how draft length, prefix accuracy, and verification timing affect decoding throughput. We show how an additional shallow loop can correct early errors and unlock subsequent predictions that were already correct. We further isolate the benefits of earlier verification for history reuse and explain why the fastest drafting depth can change with concurrency as the cost of processing active candidates increases.
\item We evaluate LoopFlash on five looped language models across five benchmarks. LoopFlash achieves the highest average speedup over \mbox{LoopSpec} on each of the five models (Figure~\ref{fig:teaser}(c)). Its geometric mean speedups range from $5.56\times$ to $13.24\times$ over greedy autoregression and from $2.03\times$ to $2.51\times$ over \mbox{dual-proposal LoopSpec}.
\end{itemize}

\section{Background and Related Work}
\label{sec:bg}
\subsection{Looped Transformers}
\label{sec:looped}
\begin{figure}[t]
\centering\includegraphics[width=\columnwidth]{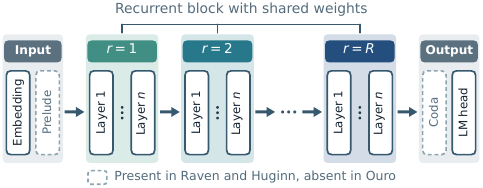}
\caption{General architecture of looped Transformers.}
\label{fig:bg}
\end{figure}

Figure~\ref{fig:bg} shows the three stages of a looped Transformer. For a prefix $x_{1:t}$ with token embeddings $X$, we write
\begin{equation}
\begin{aligned}
 E &= P(X),\\
 H^{(r)} &= \operatorname{Loop}_{\theta}(E,r), \quad r=1,\ldots,R,\\
 Z^{(r)} &= \operatorname{LMHead}\big(C(H^{(r)})\big).
\end{aligned}
\label{eq:loop}
\end{equation}
The optional \emph{prelude} $P$ processes the embeddings once. The recurrent block then runs $R$ times with shared weights $\theta$. We denote the hidden states after $r$ loops by $H^{(r)}$.

At depth $r$, the optional \emph{coda} $C$ and the LM head map $H^{(r)}$ to vocabulary logits $Z^{(r)}$.

\subsection{Self-Speculative Decoding in Looped LMs}
Speculative decoding uses a fast drafter to propose several tokens that a target model verifies in parallel \citep{leviathan}. Self-speculative decoding assigns both roles to the target model, which can draft using a subset of its layers \citep{layerskip}. In looped Transformers, weight sharing lets the model process tokens at different depths in a single \emph{step}.

LoopSpec \citep{loopspec} starts processing the next token predicted by an early loop while deeper loops verify that prediction. For a given sequence, however, the verifier can accept at most one draft token per step. \mbox{LoopAhead} \citep{loopahead} uses a lookahead drafter (LAD) to predict several successors in parallel from the target's shallow hidden states and the proposed token's embedding. Yet the separately trained LAD struggles to maintain high accuracy when predicting longer token sequences.

Retrieval offers another source of drafts \citep{rest}. CopyLoop \citep{copyloop} uses shallow loops to screen continuations copied from earlier text. \mbox{LoopFill} \citep{loopfill} merges copied continuations and shallow predictions into one candidate tree. \mbox{LoopSkim} \citep{loopskim} checks copied tokens at multiple depths and replaces them when a later prediction disagrees. Unlike these methods, LoopFlash trains low-rank adapters to match the model's own final-loop predictions, enabling its shallow loops to predict multiple future tokens more accurately.

\section{Methodology}
\label{sec:method}
\subsection{Motivation and Observations}
\label{sec:motivation}
\begin{figure*}[t]
\begin{minipage}[t]{\columnwidth}
\vspace{0pt}\centering
\begin{minipage}[c][0.322\linewidth][c]{\linewidth}
\includegraphics[width=\linewidth]{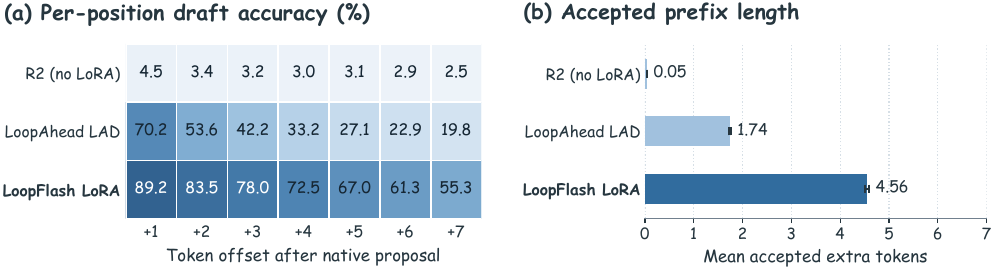}
\end{minipage}
\caption{Draft quality on \mbox{Ouro-1.4B}. \textbf{(a)}~Accuracy by position. \textbf{(b)}~Mean extra tokens accepted.}
\label{fig:obsdraft}
\end{minipage}\hfill
\begin{minipage}[t]{\columnwidth}
\vspace{0pt}\centering
\begin{minipage}[c][0.322\linewidth][c]{\linewidth}
\includegraphics[width=\linewidth]{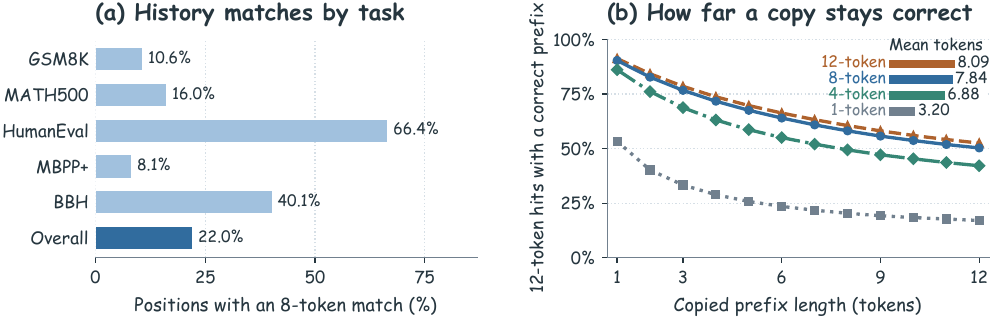}
\end{minipage}
\caption{History reuse on \mbox{Ouro-1.4B} across five benchmarks. \textbf{(a)}~8-token match rates. \textbf{(b)}~Prefix accuracy by match length.}
\label{fig:obscopy}
\end{minipage}
\end{figure*}

The effectiveness of multi-token drafting depends on both the number of tokens proposed in parallel and their prefix accuracy. Consider two eight-token drafts that each match the target's greedy continuation at seven positions. If the last token is wrong, the verifier accepts seven tokens. If the first is wrong, it accepts none.

Let $\hat y_{1:k}$ be a draft and $y_{1:k}$ the target's greedy continuation from the same input prefix. The length $L$ of their longest common prefix is the number of tokens the verifier accepts along this path. The verifier accepts at least $j$ tokens if and only if the first $j$ match. Thus,
\begin{equation}
 \mathbb E[L]
 =\sum_{j=1}^{k}\Pr(L\ge j)
 =\sum_{j=1}^{k}\Pr(\hat y_{1:j}=y_{1:j}).
 \label{eq:prefix}
\end{equation}
Equation~\eqref{eq:prefix} highlights two complementary goals. Proposing more tokens in parallel raises the upper bound on $L$ but may lengthen each decoding step. Improving early predictions can increase several terms in the sum at once because every longer prefix depends on them. This motivates us to investigate methods of long and accurate drafts.

\paragraph{Observation 1. Shallow loops can learn to generate long, accurate drafts.}
In self-speculative decoding, the final loop determines whether a proposed token is accepted. Our key insight is that the predictions used for verification can also serve as supervision for the shallow loops. Since all loops share weights, we can teach the same recurrent block to anticipate multiple full-depth predictions in parallel through low-rank adaptation.

On \mbox{Ouro-1.4B}, we compare the model's shallow loops, with and without LoRA, against a separate drafter based on \mbox{LoopAhead}~\citep{loopahead}. All three methods predict eight tokens from the same prefixes.

Figure~\ref{fig:obsdraft}(a) measures accuracy at each of the seven positions after the first token, regardless of earlier errors. Without LoRA, the shallow loops achieve less than 5\% accuracy at all seven positions. With LoRA, accuracy reaches 89.2\% at the first additional position and remains at 55.3\% at the seventh.

Figure~\ref{fig:obsdraft}(b) shows how these gains translate into longer accepted prefixes. For a correct prefix of length $L$ (Equation~\eqref{eq:prefix}), the verifier can accept $\max(L-1,0)$ tokens beyond the first. With LoRA, the average number of consecutively correct additional tokens increases from 0.05 to 4.56, substantially exceeding the 1.74 tokens achieved by the separately trained drafter.

\paragraph{Observation 2. Repeated phrases often share a continuation.}
While shallow loops can learn to predict multiple future tokens, these tokens may already appear in the prompt or previously generated text. When a phrase repeats, we can directly reuse its earlier continuation as a draft without additional model computation.

To examine how often such opportunities arise, we replay greedy responses from \mbox{Ouro-1.4B}. At each generation position, we search the history for the most recent occurrence of the last eight tokens followed by twelve known tokens. As shown in Figure~\ref{fig:obscopy}(a), we find a match at 22.0\% of generation positions. The copied continuation correctly predicts 6.52 consecutive tokens on average per match.

We further investigate how the match length affects prefix accuracy. To ensure a fair comparison, we evaluate different match lengths at the same positions where a twelve-token match exists. Figure~\ref{fig:obscopy}(b) reports the probability of correctly predicting at least $j$ consecutive tokens, corresponding to $\Pr(L\geq j)$ in Equation~\eqref{eq:prefix}. On this shared subset, increasing the match length from 1 to 8 raises the average correct prefix length from 3.20 to 7.84 tokens. Extending it to 12 yields only a modest improvement to 8.09 tokens.

\subsection{LoopFlash}
\label{sec:routesystem}
\begin{figure*}[t]
\centering\includegraphics[width=\textwidth]{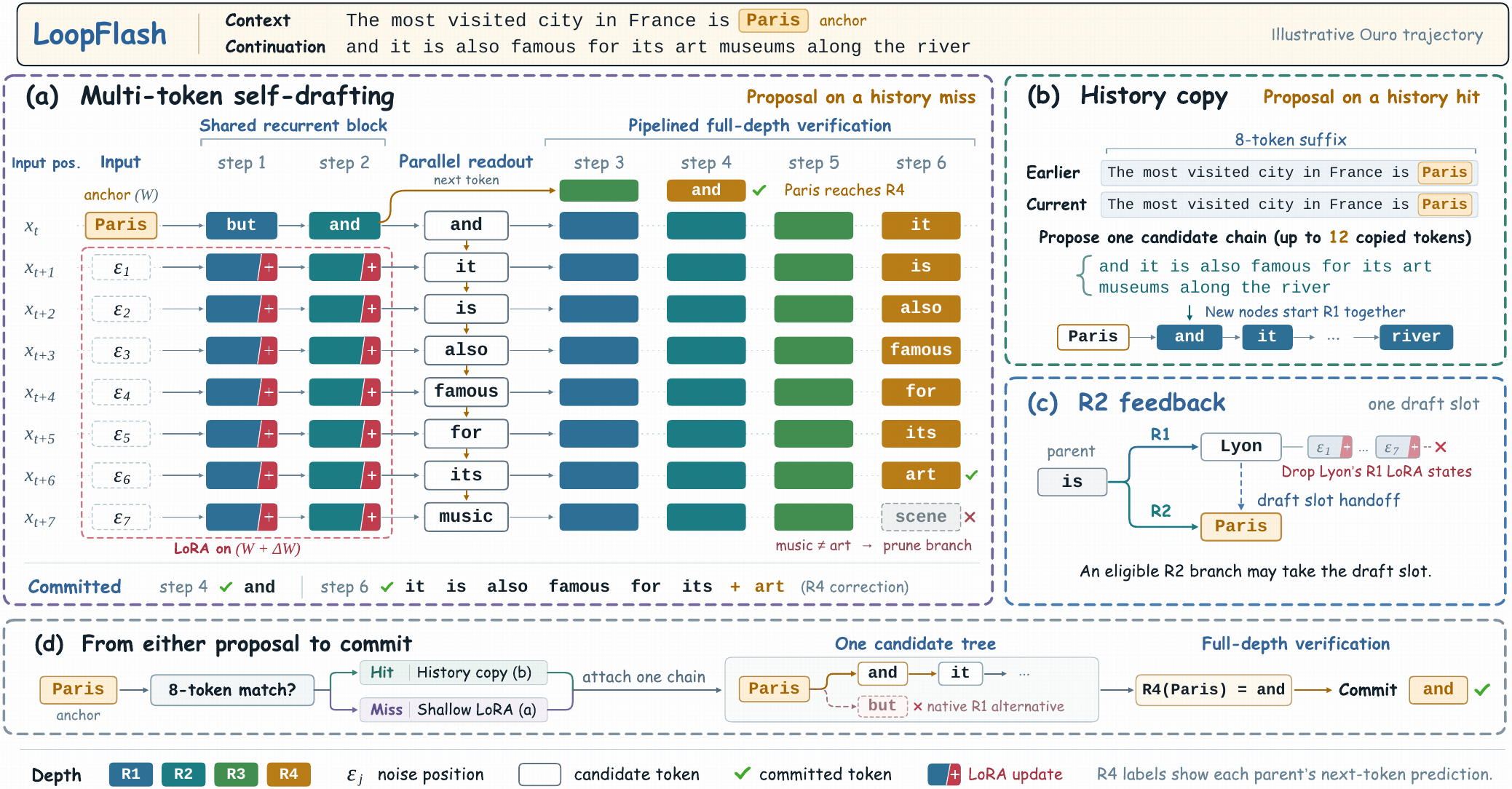}
\caption{Overview of LoopFlash on Ouro. \textbf{(a)}~Multi-token self-drafting. \textbf{(b)}~History copy. \textbf{(c)}~R2 feedback. \textbf{(d)}~Full-depth verification.}
\label{fig:framework}
\end{figure*}

Building on these observations, LoopFlash combines multi-token self-drafting with history reuse. Each draft starts from an \emph{anchor}, a token selected before its first loop. The decoder searches the request history for an earlier occurrence of the $m$-token suffix ending at the anchor. On a hit, it copies the earlier continuation and begins verifying it alongside the anchor. On a miss, the model's shallow loops predict several successors in parallel. Figure~\ref{fig:framework} illustrates both cases on Ouro with \emph{Paris} as the anchor.

Both routes extend the same candidate tree rooted at the last committed token. Each draft forms a chain below its anchor, and siblings represent alternative tokens at the same position. A node requires $H$ steps to reach full depth. Because all loops share weights, LoopFlash can advance the node and its successors in the same batch even at different depths. Intermediate predictions guide branch selection, but only the root's full-depth prediction determines the next token.

\paragraph{(a) Multi-token self-drafting.}
To draft $K+1$ tokens in parallel, LoopFlash processes the anchor $x_t$ and $K$ temporary \emph{noise positions} together for $d<R$ loops. We initialize each noise position with the embedding of a token sampled uniformly from the vocabulary. The noise positions attend to the prefix through $x_t$ and to one another in both directions. Ordinary tokens, including the anchor, cannot attend to noise positions.

We activate LoRA only at noise positions~\citep{lora,gatedmtp}. For a frozen projection $W$ and input row $h$, we compute
\begin{equation}
 f(h)=
 \begin{cases}
   (W+\Delta W)h & \text{at a noise position},\\
   Wh & \text{otherwise},
 \end{cases}
 \label{eq:lora}
\end{equation}
where $\Delta W=(\alpha/\rho)UV$. We train only the factors $U$ and $V$, with adapter rank $\rho$ and scaling parameter $\alpha$.

At depth $d$, the model's own LM head reads out all $K+1$ predictions in parallel. The anchor predicts $\hat y_1$, and noise position $\epsilon_j$ at $t+j$ predicts $\hat y_{j+1}$. In Figure~\ref{fig:framework}(a) ($K=7$), \emph{Paris} predicts \emph{and} at R2. In the same readout, $\epsilon_1$ predicts \emph{it} without taking \emph{and} as input.

The anchor follows the original causal computation and can continue to full depth. The noise states, however, are computed from random token embeddings and may depend on later positions. LoopFlash therefore discards these states and attaches the predicted token IDs as a candidate chain below the anchor. Newly created nodes start at the first loop, while matching children already in the tree retain their causal states.

\paragraph{Training.}
We train the LoRA adapters to anticipate the target model's own full-depth predictions. We sample anchors $x_t$ from its greedy continuations independently of history matches. At depth $R$, the frozen model reads $x_{1:t+j}$ and predicts $x_{t+j+1}$ with distribution $p^\star_j$. At depth $d$, we read the distribution $p_j$ for the same token from $\epsilon_j$, using only $x_{1:t}$ and the $K$ noise positions.

As Equation~\eqref{eq:prefix} shows, an error at $\epsilon_1$ can invalidate all $K$ extra tokens, whereas an error at $\epsilon_K$ affects only one. We therefore combine Uno's $\ell_1$ term~\citep{uno} with the exponentially decaying position weights used in DFlash~\citep{dflash},
\begin{equation}
 \mathcal L=\frac{1}{K}\sum_{j=1}^{K}
 e^{-(j-1)/7}\,\lVert p_j-p^\star_j\rVert_1 .
 \label{eq:loss}
\end{equation}

\begin{figure*}[t]
\centering
\includegraphics[width=\textwidth]{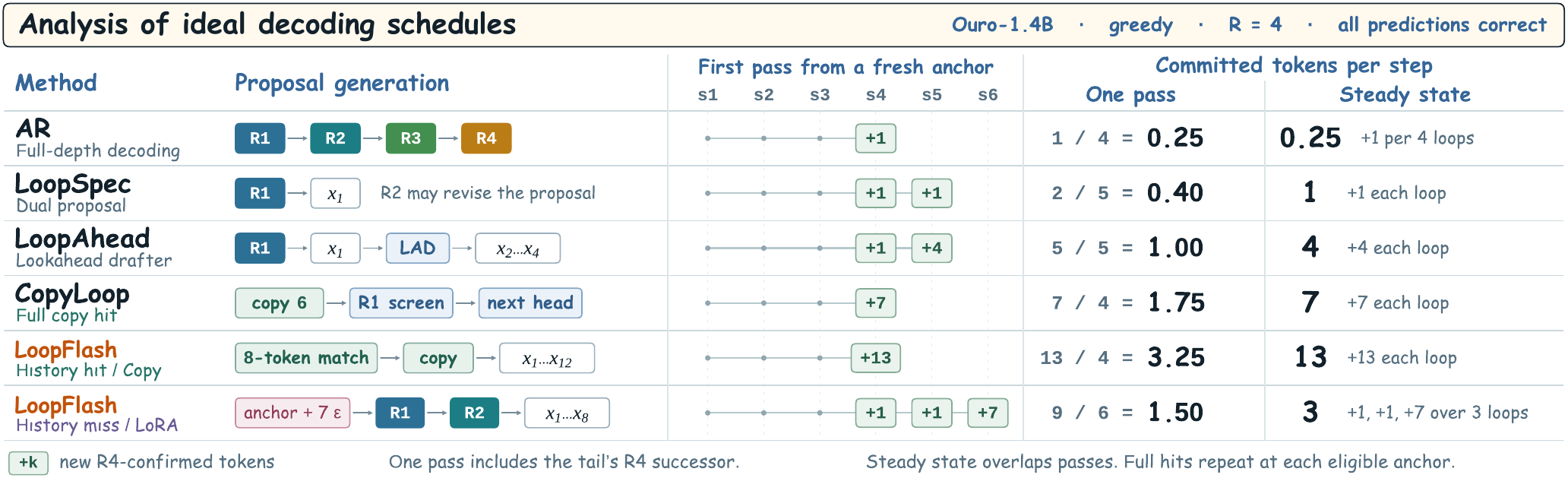}
\caption{Ideal decoding schedules on \mbox{Ouro-1.4B}, with first-pass and steady-state commit rates in tokens per step.}
\label{fig:ideal}
\end{figure*}

\paragraph{(b) History copy.}
The history $x_{1:t}$ includes the prompt, the committed output and any unverified tokens on the path to the anchor $x_t$. Adapting prompt lookup decoding~\citep{pld}, LoopFlash searches for the most recent occurrence of the $m$-token suffix with at least $c$ known successors. We perform this lookup on the CPU by finding the largest index $i$ satisfying
\[
 x_{i-m+1:i}=x_{t-m+1:t},\qquad m\le i\le t-c .
\]

On a hit, LoopFlash copies the token IDs $x_{i+1:i+c}$ to form a single candidate chain below $x_t$. It reuses matching children and keeps the longest prefix that fits the remaining output and node budgets. The model computes each new candidate's hidden state in the current context using causal attention.

Since all token IDs are available before the anchor's first loop, the new candidates can start verification alongside the anchor. In Figure~\ref{fig:framework}, LoopFlash begins verifying the token \emph{it} two steps earlier with history copy (b) than with self-drafting (a).

\paragraph{(c) Feedback.}
When a later loop revises a proposal, LoopFlash can redirect drafting to a new anchor. In Figure~\ref{fig:framework}(c), \emph{Paris} replaces \emph{Lyon} as the anchor, while \emph{Lyon} remains a candidate for verification. An alternative feedback policy selectively prunes branches that conflict with the revised proposal (Appendix~\ref{app:feedback}).

\paragraph{(d) Full-depth verification.}
When the root reaches depth $R$, LoopFlash commits its greedy prediction. A matching child becomes the new root and retains its state and subtree. If no child matches, LoopFlash creates a new root for the same token. Since the root attends only to the committed prefix, pruning preserves the greedy AR output under identical arithmetic, initial states and tie breaking (Appendix~\ref{app:training}). LoopFlash repeats this process within the same step as long as the new root is at depth $R$. At step~6 in Figure~\ref{fig:framework}(a), LoopFlash commits seven tokens by accepting six draft tokens and correcting \emph{music} to \emph{art}.

\subsection{From Correct Prefixes to Throughput}
\label{sec:throughput}

\paragraph{Decoding throughput.}
Equation~\eqref{eq:prefix} characterizes the expected length of a draft's correct prefix. However, even drafts with equally long correct prefixes can yield different throughput depending on when their tokens enter verification and how long each decoding step takes.

Let $C_s$ denote the number of tokens committed at step $s$ and $\tau_s$ the duration of that step, including scheduling, drafting and verification. Over $S$ decoding steps, \mbox{the throughput is given by}
\begin{equation}
 T=\frac{\sum_{s=1}^{S} C_s}{\sum_{s=1}^{S} \tau_s}
   =\frac{\overline C}{\overline \tau}.
 \label{eq:throughput}
\end{equation}
To compare methods with different numbers of loops per step, we equivalently express throughput as the product of committed tokens per loop and loops per second. On \mbox{Raven-OLMo-2}, LoopFlash ranks second in both metrics yet achieves the highest throughput (Figure~\ref{fig:teaser}(b)).

\paragraph{Ideal decoding schedules.}
Figure~\ref{fig:ideal} compares ideal decoding schedules on \mbox{Ouro-1.4B} ($H=4$). We consider a single request with perfect proposals and uninterrupted verification. Each node entering verification at step~$s$ commits its successor at step~$s+H-1$. Consequently, \emph{the steady-state commit rate equals the rate at which new token positions enter verification.} AR starts one new position every four steps, whereas LoopSpec starts one every step.

Consider a $k$-token LoopFlash draft whose last candidate enters verification $\ell$ steps after the anchor. At full depth, this candidate commits the token following the draft, yielding $k+1$ commits in $H+\ell$ steps. However, it can already propose that token as the next anchor after its first loop. For fixed $k$ and $\ell$, successive passes therefore start $\ell+1$ steps apart. The resulting commit rates are
\begin{equation}
 \overline C_{\rm first}=\frac{k+1}{H+\ell},\qquad
 \overline C_{\rm steady}=\frac{k+1}{\ell+1}.
 \label{eq:cadence}
\end{equation}

\begin{table*}[!t]
\caption{Speedup over AR for greedy decoding ($\pm$ standard error). Percentages show throughput changes relative to LoopSpec.}
\label{tab:main}
\centering\includegraphics[width=\textwidth]{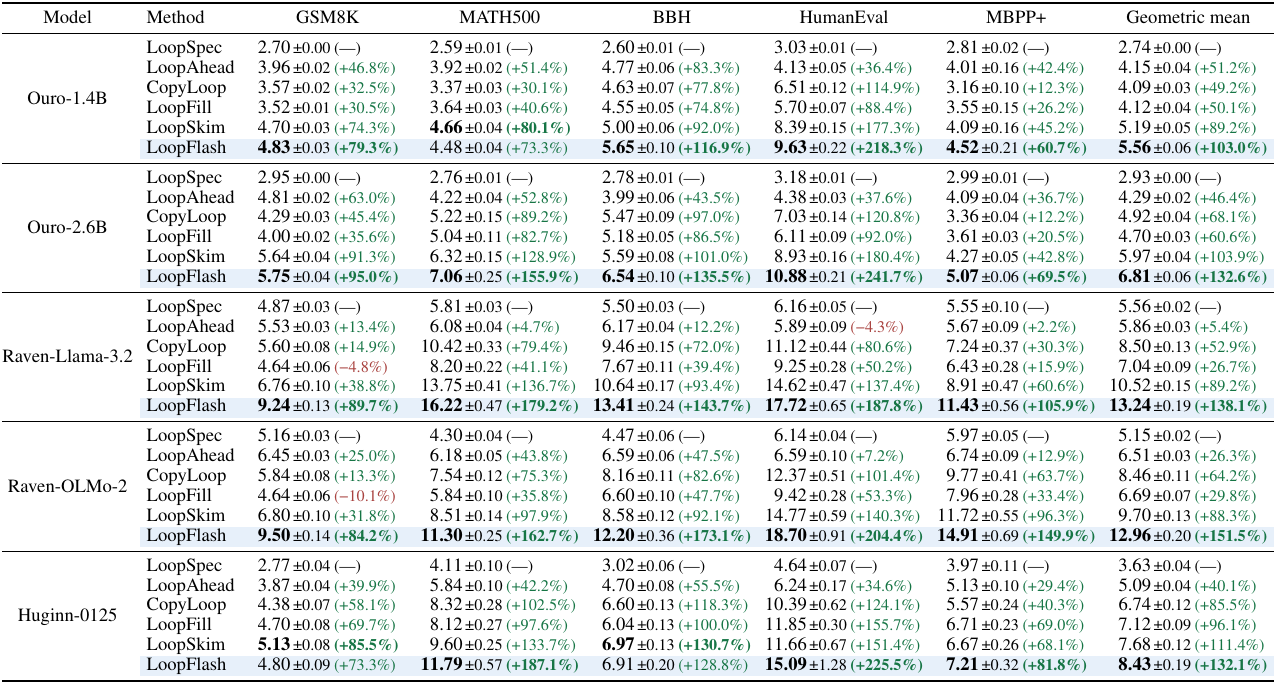}
\end{table*}

On a history miss, LoopFlash starts verifying the last of eight draft tokens at step~3 ($\ell=2$). The next pass begins at step~4, before the first ends at step~6. Equation~\eqref{eq:cadence} gives $1.5$ commits per step on the first pass and $3$ in steady state under repeated misses.

On consecutive history hits, both LoopFlash and CopyLoop start verifying all $k$ copies alongside the anchor ($\ell=0$), sustaining $k+1$ commits per step. Holding the draft length at eight, eliminating the two-step delay raises LoopFlash's ideal steady-state rate from 3 to 9 commits per step. Actual throughput also depends on prefix accuracy and step time.

\paragraph{Computational cost.}
The ideal schedules above assume perfect predictions. In practice, when a $k$-token draft has a correct prefix of length $L$, the decoder may have already spent several steps processing the $k-L$ candidates it must discard.

Let $N_s$ count the ordinary nodes advanced at step~$s$, each occupying one row in the recurrent block. Each token committed after prefill requires $H$ advances of its parent. Over $S$ steps of complete requests, let $U_{\rm extra}$ denote the remaining advances on pruned branches and unused tails. Thus,
\begin{equation}
 \overline N=H\overline C+U_{\rm extra}/S.
 \label{eq:work}
\end{equation}
In the ideal steady state of Figure~\ref{fig:ideal}, $U_{\rm extra}/S$ vanishes. Equation~\eqref{eq:work} thus gives \mbox{$\overline N/\overline C=H=4$} ordinary node advances per committed token for both routes. Self-drafting additionally processes seven noise positions twice for every nine commits. Before padding, this increases the cost from 4 rows per committed token for history copy to \mbox{$4+14/9\approx5.56$} for self-drafting.

An earlier draft readout can increase commits per step by starting verification sooner, but may also introduce additional computation if prefix accuracy declines. At low concurrency, the GPU can often process these extra rows at little cost by sharing weight reads across candidates. As concurrency increases, the additional computation can substantially increase step time, potentially reversing the throughput gain (Equation~\eqref{eq:throughput} and Section~\ref{sec:readout}).
\section{Experiments}
\label{sec:experiments}

\subsection{Experimental Setup}
\paragraph{Models and benchmarks.}
We evaluate LoopFlash on five models. Ouro-1.4B and Ouro-2.6B run for four loops per token, while \mbox{Raven-Llama-3.2}, \mbox{Raven-OLMo-2} and \mbox{Huginn-0125} run for 32 \citep{ouro,raven,huginn}. Each model processes 2,901 prompts from GSM8K (1,319), MATH500 (500), BBH (540), HumanEval (164) and MBPP+ (378) \citep{gsm,math,bbh,humaneval,mbpp,evalplus}. For Table~\ref{tab:main}, all methods use identical input tokens and match a reference output length for each prompt.

\begin{figure}[t]
\centering\includegraphics[width=\columnwidth]{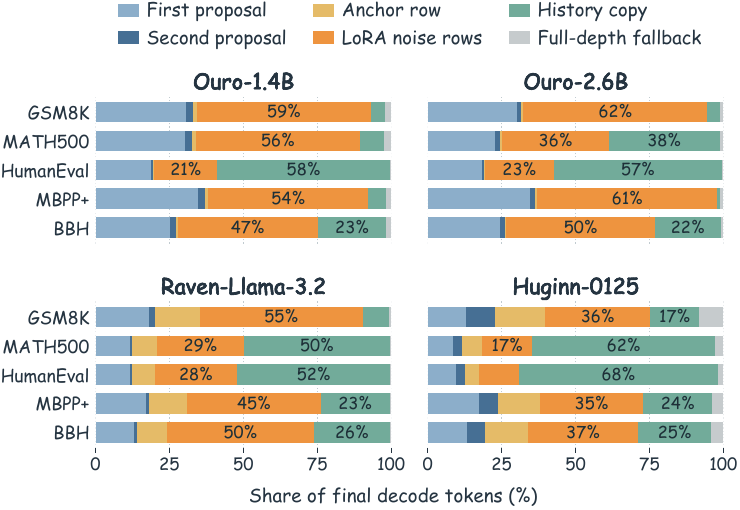}
\caption{Distribution of committed tokens by source.}
\label{fig:sources}
\end{figure}

\paragraph{Baselines and decoding settings.}
We compare LoopFlash with AR, dual-proposal LoopSpec, LoopAhead, CopyLoop, LoopFill and the learned-head variant of LoopSkim. Unless otherwise noted, we decode greedily in BF16 with one request per GPU. LoopSpec and LoopFlash both use R1/R2 for native proposals on Ouro. On the 32-loop models, LoopSpec uses R2/R8 and LoopFlash uses R4/R8. Each LoopFlash step spans one loop on Ouro ($H=4$) and two on the other models ($H=16$). We train a rank-64 LoRA adapter per model (Appendix~\ref{app:training}). LoopFlash copies up to 12 tokens after an 8-token match on Ouro and up to 20 tokens after a 12-token match on the 32-loop models. On a history miss, LoopFlash reads out eight draft tokens after two steps.

\paragraph{Metrics.}
We start timing after prefill produces the first token of each response. For each task, we compute throughput (tokens/s) by dividing the total number of subsequent tokens by the total time spent on scheduling, drafting and verification (Equation~\eqref{eq:throughput}). Speedup is the ratio of a method's throughput to that of the baseline.

\subsection{Main Results}
\label{sec:main}

Table~\ref{tab:main} shows that LoopFlash outperforms LoopSpec on all 25 model--task pairs and achieves the highest throughput on 22 of them. Across models, its geometric mean speedups are $5.56$--$13.24\times$ over AR and $2.03$--$2.51\times$ over LoopSpec. Across the five models, LoopFlash achieves \mbox{7.3\%--33.6\%} higher geometric mean throughput than LoopSkim. This advantage persists on all five models when both methods include BBH in training (Appendix~\ref{app:skim-training}). Under natural stopping, LoopFlash's pooled task score is within half a percentage point of AR's on every model (Appendix~\ref{app:generation}).

On every model, LoopFlash achieves its largest speedup over LoopSpec on HumanEval. Even the smallest speedup on HumanEval ($2.88\times$) exceeds the largest on MBPP+ ($2.50\times$). To explore why these two code generation tasks differ, we trace each output token to its source.

\begin{figure}[t]
\centering\includegraphics[width=\columnwidth]{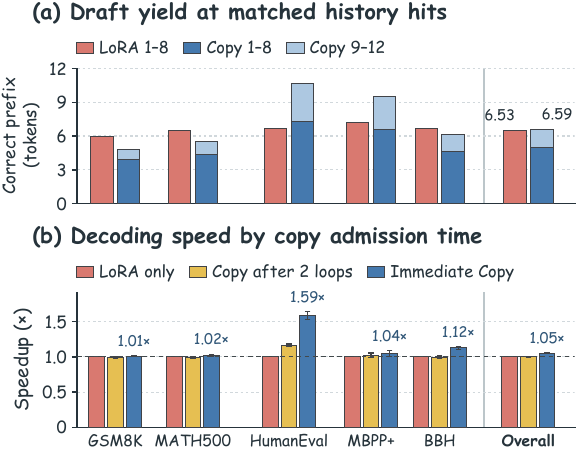}
\caption{History copy on \mbox{Ouro-1.4B}. \textbf{(a)}~Mean correct prefix length per hit. \textbf{(b)}~Speedup over self-drafting alone.}
\label{fig:routes}
\end{figure}

\begin{table*}[t]
\centering
\caption{Component ablation on \mbox{Ouro-1.4B}. All configurations use R1 and R2 proposals. R2 feedback controls draft handoff.}
\label{tab:ablation}
\includegraphics[width=\textwidth]{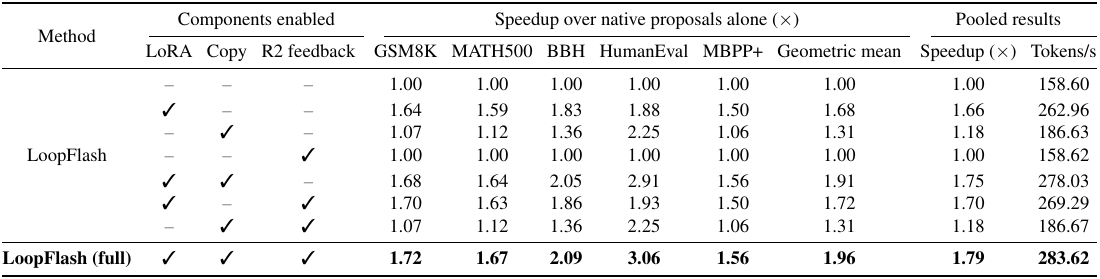}
\end{table*}

\subsection{Where Do Committed Tokens Come From?}
\label{sec:sources}
Figure~\ref{fig:sources} counts each committed token once. We credit the source that first created the corresponding edge in the candidate tree, or the verifier if no proposal matched.

The distribution of token sources varies substantially by task. On all four models, history copy supplies the largest share on HumanEval, while self-drafting does so on MBPP+, GSM8K and BBH. On \mbox{Ouro-2.6B}, for example, the shares of history copy and self-drafting are 57.0\% and 23.5\% on HumanEval, versus 0.9\% and 61.5\% on MBPP+.

The two routes together supply a majority of tokens in all 20 model--task pairs. For each model, their combined share peaks on HumanEval (\mbox{80.1\%--87.4\%}), as does the speedup over LoopSpec.

\subsection{Why Give History Copy Priority?}
\label{sec:routes}

When a phrase repeats, LoopFlash can copy the earlier continuation or let the model draft its own. Copying could improve throughput in two ways. A copy may yield a longer correct prefix, and on \mbox{Ouro-1.4B} the verifier can start processing it two steps earlier.

\begin{figure}[t]
\centering\includegraphics[width=\columnwidth]{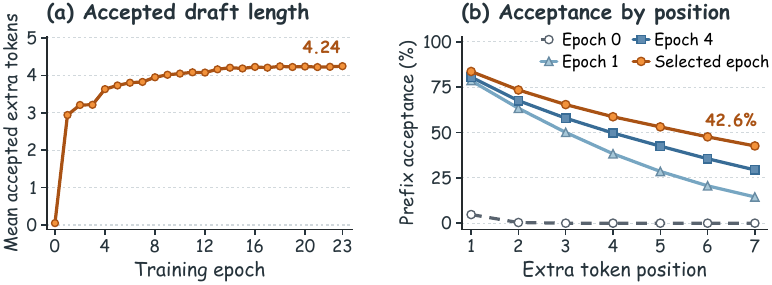}
\caption{LoRA training on \mbox{Ouro-1.4B}. \textbf{(a)}~Mean extra tokens accepted per draft. \textbf{(b)}~Prefix acceptance by position.}
\label{fig:training}
\end{figure}

\paragraph{Draft quality.}
We replay greedy responses and compare both routes at the same 124,285 positions with a history match and at least twelve tokens remaining (Figure~\ref{fig:routes}(a)). With eight-token drafts, the mean correct prefix length is 6.53 tokens for self-drafting and 4.95 for copying. Extending the copy to twelve tokens raises its mean to 6.59.

\paragraph{Verification timing.}
To match the timing of self-drafting, we introduce a delayed copy policy. It retrieves the continuation when the anchor is created but waits two steps before adding it to the candidate tree. Both copy policies use the same lookup rule and fall back to self-drafting on misses. Across all 2,901 requests, delayed copy nearly matches the pooled throughput of self-drafting alone (268.54 vs.\ 269.29 tokens/s). Immediate copy reaches 283.62 tokens/s, a 5.3\% gain over self-drafting alone (Figure~\ref{fig:routes}(b)).

Compared with delayed copy, immediate copy lets LoopFlash commit 6.4\% more tokens per step while increasing step time by only 0.8\%. This yields a 5.6\% increase in throughput (Appendix~\ref{app:matched}).

\paragraph{History coverage.}
On both code benchmarks, a twelve-token copy matches more than nine consecutive tokens per hit on average. Among replay positions with at least twelve tokens remaining, 70.5\% have a history match on HumanEval, compared with only 9.6\% on MBPP+. Relative to self-drafting alone, immediate copy improves throughput by 58.6\% and 4.0\%, respectively.

\subsection{How Does Self-Drafting Improve?}
\label{sec:learnedprefix}

On \mbox{Ouro-1.4B}, the fraction of fully correct eight-token drafts nearly triples during LoRA training, from 14.5\% at epoch 1 to 42.6\% at epoch 23. The mean number of accepted extra tokens per draft rises from 2.94 to 4.24 (Figure~\ref{fig:training}).

\begin{figure}[t]
\centering\includegraphics[width=\columnwidth]{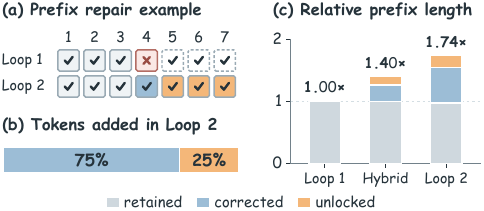}
\caption{Prefix repair on \mbox{Ouro-1.4B}. \textbf{(a)}~Dashed boxes mark correct predictions after an error. \textbf{(b)}~Tokens corrected or unlocked in loop two. \textbf{(c)}~Mean extra tokens accepted relative to loop one.}
\label{fig:prefixrepair}
\end{figure}

In Figure~\ref{fig:prefixrepair}(a), the first loop predicts six of seven extra tokens correctly, but only the first three can be accepted. Correcting the fourth lets the verifier accept all seven. We compare the two readouts of a fixed two-loop adapter at 3,125 held-out anchors where both predict the first token correctly. Of the tokens newly accepted in loop two, 25\% were already correct but blocked by an earlier error in loop one (Figure~\ref{fig:prefixrepair}(b)).

The second loop raises the mean number of accepted extra tokens from 2.71 to 4.71. In offline replay, we replace only the first error with the second loop's prediction at that position. This hybrid yields 3.79 accepted extra tokens per draft, recovering 54.2\% of the gain (Figure~\ref{fig:prefixrepair}(c), Appendix~\ref{app:depth}).

\subsection{When Should the Decoder Read the Draft?}
\label{sec:readout}

We train a separate adapter for each readout depth. On all four models tested, three-step drafting yields the longest correct prefixes but the lowest throughput. For single requests, one step is fastest on Ouro and two on Raven (Appendix~\ref{app:full-depth}).

The fastest readout depth also depends on concurrency. On \mbox{Ouro-1.4B}, one-step drafting commits more tokens per step than two-step drafting at every tested concurrency level. However, at $B=32$, one-step drafting commits 6.3\% more tokens per step, but each step takes 22.6\% longer. Two-step drafting achieves the highest pooled throughput at all tested concurrency limits from 4 to 64 (Appendix~\ref{app:batch}).

\subsection{Component Ablation}
\label{sec:ablate}

We evaluate all eight configurations in the same \mbox{Ouro-1.4B} decoder, with native proposals alone as the baseline \mbox{(Table~\ref{tab:ablation})}. With R2 feedback disabled, the two drafting routes together outperform either alone on all five tasks. With both routes enabled, R2 feedback improves pooled throughput by a further 2.0\%.

Overall, LoopFlash commits $2.08\times$ as many tokens per step as the baseline while increasing step time by 16.2\%. This yields a $1.79\times$ pooled speedup.

\section{Conclusion}
We introduced LoopFlash, a self-speculative decoder that combines multi-token self-drafting with history reuse for looped language models. With low-rank adapters at temporary positions, the model's shallow loops learn to anticipate its full-depth predictions for several future tokens in parallel. If the current suffix has appeared before in the prompt or generated text, LoopFlash reuses the earlier continuation as its draft. Across five models and five benchmarks, its geometric mean speedup ranges from $5.56\times$ to $13.24\times$ over greedy autoregression and from $2.03\times$ to $2.51\times$ over dual-proposal LoopSpec.

\bibliography{references}
\bibliographystyle{icml2027}
\clearpage
\appendix
\paragraph{Appendix Overview.}
We first ask when longer correct prefixes justify waiting an extra loop for a draft~(\ref{app:depth}).
We then examine how throughput scales under continuous batching and why the fastest readout depth changes with concurrency~(\ref{app:batch}).
For history reuse, we separate the effects of draft accuracy and earlier verification~(\ref{app:admission}).
We analyze proposal feedback~(\ref{app:feedback}) and gains over LoopSkim~(\ref{app:loopskim}), then assess quality and speed under natural stopping~(\ref{app:generation}).
We close with hyperparameters~(\ref{app:sensitivity}), decoding and training~(\ref{app:training}), the evaluation protocol~(\ref{app:protocol}), and concurrent work~(\ref{app:concurrent}).

\section{Understanding Draft Depth}
\label{app:depth}
A later readout can improve a draft but delays verification. We examine how this trade-off affects throughput.

\subsection{Comparing Draft Quality at Matched Positions}
\label{app:common}
LAD extends the R1 prediction on \mbox{Ouro-1.4B}, while LoopFlash extends the R2 prediction. Does the gap in Figure~\ref{fig:obsdraft} persist when both predict the first token correctly? We replay 2,901 greedy responses at positions with at least eight tokens left. A correct prefix of length $L$ relative to the R4 output contributes \mbox{$\max(L-1,0)$} extra tokens.

\begin{table}[!ht]
\centering
\caption{Mean extra tokens accepted per draft on \mbox{Ouro-1.4B}. The last row requires a correct first token at both R1 and R2.}
\label{tab:common}
\footnotesize
\setlength{\tabcolsep}{2pt}
\begin{tabular*}{\columnwidth}{@{\extracolsep{\fill}}lrrrr@{}}
\toprule
Positions & Count & No LoRA & LAD & Ours\\
\midrule
All eligible & 560,747 & 0.05 & 1.84 & 4.78\\
History misses & 435,310 & 0.05 & 1.74 & 4.56\\
Misses, both correct & 391,846 & 0.05 & 1.92 & 4.90\\
\bottomrule
\end{tabular*}
\end{table}

Figure~\ref{fig:obsdraft} covers 435,310 positions with no eight-token match followed by twelve known tokens. R1 and R2 both predict the first token correctly at 391,846 of them. On this subset, LoopFlash averages 4.90 extra tokens versus 1.92 for LAD (Table~\ref{tab:common}). The gap is 2.98 tokens (paired 95\% CI $[2.95,3.00]$, 4,000 bootstrap samples of requests within tasks).

Matching the first token leaves differences in readout depth and vocabulary. LAD expands its 8,192-token vocabulary with context tokens to at most 16,384 entries. Both R2 variants use the full vocabulary and identical noise inputs. Extending LAD from three to seven extra predictions leaves the first three unchanged on all 3,616 development anchors in Figure~\ref{fig:teaser}(a).

\subsection{What Does the Second Loop Improve?}
We fix the two-loop adapter and compare readouts on 3,568 held-out anchors. Moving all readouts from R1 to R2 raises the mean from 2.38 to 4.29 extra tokens. Delaying only the anchor readout yields 2.44. Delaying only the seven noise readouts yields 4.14, recovering 92\% of the gain.

\begin{table}[!ht]
\centering
\caption{Extra tokens accepted at the 3,125 anchors where R1 and R2 both predict the first token correctly. Means are per anchor.}
\label{tab:repair}
\footnotesize\setlength{\tabcolsep}{2.1pt}
\begin{tabular*}{\columnwidth}{@{\extracolsep{\fill}}lrrrr@{}}
\toprule
Readout & Retained & Corrected & Unlocked & Mean\\
\midrule
Loop 1 & 8,459 & 0 & 0 & 2.71\\
Hybrid & 8,459 & 2,198 & 1,192 & 3.79\\
Loop 2 & 8,242 & 4,853 & 1,616 & 4.71\\
\bottomrule
\end{tabular*}
\end{table}

R2 lengthens 2,141 prefixes (Table~\ref{tab:repair}). Of 6,469 newly accepted tokens, R2 corrects 4,853 and unlocks 1,616 that were already correct at R1 but followed an error. The latter occur in 927 of the longer prefixes (43.3\%). R2 loses 217 previously accepted tokens, for a net gain of 6,252. The hybrid uses the reference to locate the first R1 error and replaces only that prediction with its R2 counterpart.

\paragraph{Information flow across noise positions.}
We vary masks at inference on all 3,568 anchors with the adapter fixed. R2 relies mainly on information from earlier noise positions. Access to earlier positions alone yields 4.28 extra tokens, nearly matching bidirectional attention (4.29). Access to later ones alone yields 1.12, close to blocking all other noise positions (1.10). Causal masks in both loops yield 4.25.

\subsection{Training for Different Draft Depths}
\begin{figure}[!ht]
\centering\includegraphics[width=\columnwidth]{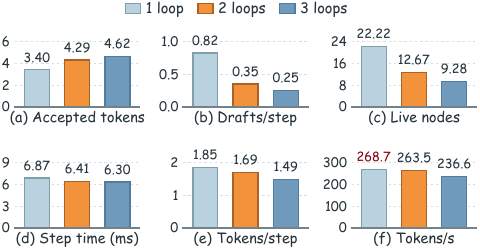}
\caption{Draft depth on \mbox{Ouro-1.4B} without copy or handoff. \textbf{(a)}~Mean extra tokens accepted per held-out anchor. \textbf{(b--f)}~Decoding performance across 2,901 requests.}
\label{fig:draftdepth}
\end{figure}
How much of the gap at R1 comes from reading a two-loop adapter early? We train separate adapters from scratch on the same 7,478 trajectories with fixed rank and draft width. Development scores peak at epochs 25, 23 and 21 for R1, R2 and R3, respectively. On the same 3,568 anchors, the R1 adapter raises the one-loop mean from 2.38 to 3.40 extra tokens. The R2 and R3 adapters reach 4.29 and 4.62.

To isolate self-drafting, we disable copy and handoff (Figure~\ref{fig:draftdepth}). Deeper drafts occupy the sole slot longer. LoopFlash completes 0.82, 0.35 and 0.25 drafts per step at one, two and three loops. From one to three loops, commits fall from 1.85 to 1.49 tokens per step and throughput from 268.74 to 236.56~tokens/s despite longer correct prefixes.

\twocolumn[{
\begin{minipage}{\textwidth}
\captionsetup{type=figure}
\centering\includegraphics[width=\linewidth]{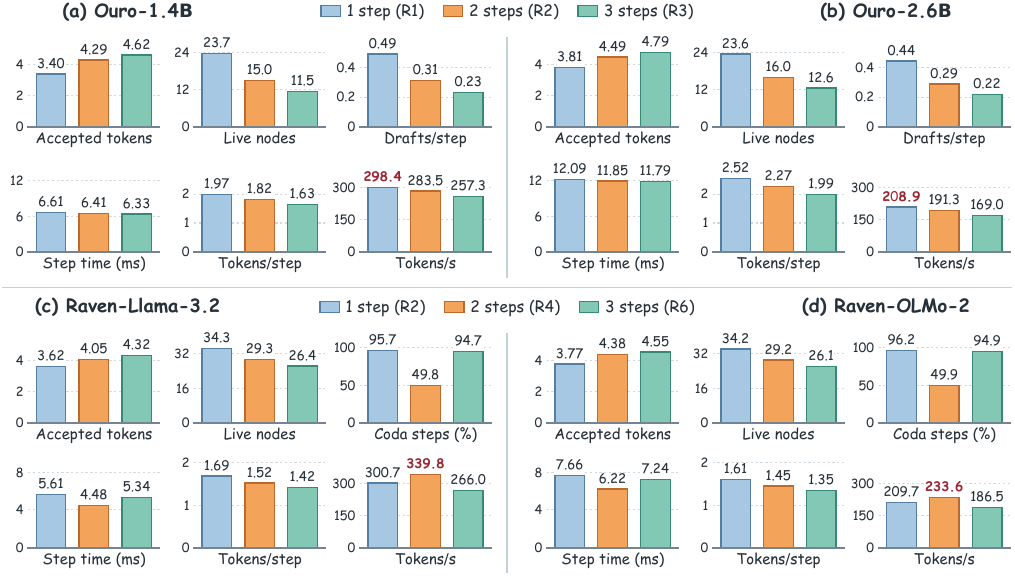}
\caption{Draft depth with copy and feedback on \textbf{(a, b)}~Ouro and \textbf{(c, d)}~Raven. Draft quality is measured on held-out anchors and decoding performance on 2,901 requests per model. Red marks peak throughput.}
\label{fig:deployment}
\end{minipage}\par\medskip
}]
\subsection{How Does Draft Depth Affect Throughput?}
\label{app:full-depth}
With copy and feedback enabled, moving the readout from step two to step one increases commits per step on all four models (Figure~\ref{fig:deployment}). Only Ouro gains throughput. By Equation~\eqref{eq:throughput}, the percentage gain in commits per step must exceed the percentage increase in step time.

We keep native proposal depths fixed and allow one draft slot and up to 128 live nodes. Each depth uses its own adapter. Steps one to three correspond to R1, R2 and R3 on Ouro and R2, R4 and R6 on Raven. We omit \mbox{Huginn-0125} because only an R4 adapter is available.

We pair runs by prompt, output length and GPU, then resample paired requests 4,000 times within each task and GPU. Each Raven comparison uses its own R4 baseline. The R4 runs differ by less than 0.05\% in throughput per model. Figure~\ref{fig:deployment} uses the R4 run paired with R6. Only the R4 adapter on Raven-Llama uses staged training, so the training schedule also varies with depth.

\begin{table}[!ht]
\centering
\caption{Pooled throughput change relative to two-step drafting (one request per GPU, paired 95\% confidence intervals).}
\label{tab:full-depth}
\setlength{\tabcolsep}{3pt}
\resizebox{\columnwidth}{!}{%
\begin{tabular}{@{}lcc@{}}
\toprule
Model & First step & Third step\\
\midrule
Ouro-1.4B & $+5.3\%\,[+4.4,+6.2]$ & $-9.3\%\,[-10.0,-8.5]$ \\
Ouro-2.6B & $+9.2\%\,[+7.5,+11.0]$ & $-11.6\%\,[-13.1,-10.2]$ \\
Raven-Llama-3.2 & $-11.5\%\,[-12.8,-10.2]$ & $-21.7\%\,[-23.0,-20.4]$ \\
Raven-OLMo-2 & $-10.2\%\,[-12.0,-8.4]$ & $-20.2\%\,[-21.9,-18.4]$ \\
\bottomrule
\end{tabular}}
\end{table}

\newpage
\paragraph{Earlier verification on Ouro.}
An R1 child can finish a one-loop draft as its parent reaches R2. Verification starts one step earlier. On \mbox{Ouro-1.4B}, completed drafts per step rise from 0.31 to 0.49 and commits from 1.82 to 1.97. On \mbox{Ouro-1.4B} and \mbox{Ouro-2.6B}, commits per step rise by 8.6\% and 11.4\% while steps take 3.2\% and 2.0\% longer. Throughput rises by 5.3\% and 9.2\%, respectively (Table~\ref{tab:full-depth}).

\paragraph{Sharing the coda on Raven.}
At R4, native and learned proposals share a coda pass. Reading the draft at R2 starts verification one step earlier but spreads readouts across odd and even steps. The coda runs on about 96\% of steps, up from 50\%. Commits per step rise by 10.9\% on Raven-Llama and 10.6\% on Raven-OLMo, but steps take 25.3\% and 23.1\% longer, respectively. Both models peak at R4.

\paragraph{Waiting for a third step.}
Three steps yield the longest correct prefixes on held-out anchors but the lowest throughput on all four models. Relative to two steps, commits per step fall by 6.6--12.1\%. Step time falls by at most 1.2\% on Ouro and rises on Raven, where R6 again requires the coda on about 95\% of steps.

On Ouro, one-step drafting achieves the highest single-request throughput but keeps more candidates active. As concurrency increases, the cost of processing these additional candidates can outweigh the benefit of committing more tokens per step. We examine this trade-off under continuous batching in Appendix~\ref{app:batch}.

\twocolumn[{
\begin{minipage}{\textwidth}
\captionsetup{type=table}
\caption{Pooled throughput under continuous batching on \mbox{Ouro-1.4B}. Bold marks the fastest draft depth at each concurrency limit $B$.}
\label{tab:batch}
\centering
\includegraphics[width=\linewidth]{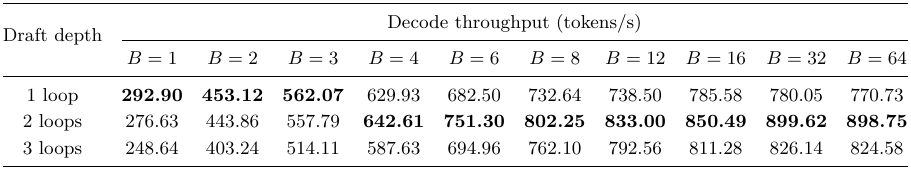}
\end{minipage}\par\medskip
\begin{minipage}{\textwidth}
\captionsetup{type=figure}
\centering\includegraphics[width=\linewidth]{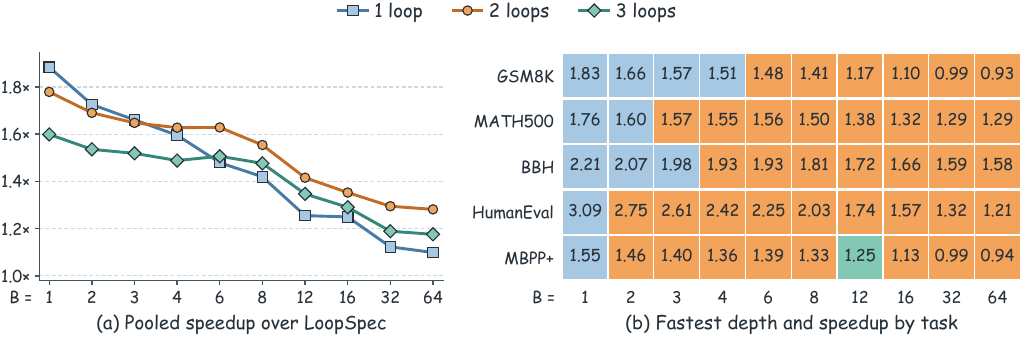}
\caption{Speedup over LoopSpec at matched concurrency limits on \mbox{Ouro-1.4B}. \textbf{(a)}~Pooled speedup by draft depth. \textbf{(b)}~Fastest depth (color) and its speedup (number) by task.}
\label{fig:batch}
\end{minipage}\par\medskip
}]
\section{Continuous Batching}
\label{app:batch}
\subsection{How Does Throughput Scale with Concurrency?}
At all ten concurrency limits on \mbox{Ouro-1.4B}, two-loop LoopFlash delivers \mbox{$1.28$--$1.78\times$} the pooled decode throughput of LoopSpec (Figure~\ref{fig:batch}(a)). The speedup is \mbox{$1.21$--$1.71\times$} including admission, prefill and first-token generation.

\paragraph{Evaluation.}
For each task and limit, we compare AR, dual-proposal LoopSpec and three LoopFlash variants on the same GPU. Each draft depth uses its own adapter. All five share a batching runtime distinct from the single-request runtime of Table~\ref{tab:main} and Figure~\ref{fig:deployment}, even at $B=1$.

Within each task, we queue requests in benchmark order. Between steps, we admit requests until $B$ are active or the next request would exceed the 32\,GiB KV cache budget. Each LoopFlash request has up to 128 live nodes and one draft slot. Copy and feedback remain enabled.

We match the output lengths in Table~\ref{tab:main} and divide the 581,054 tokens generated after prefill by total decode time across all 2,901 requests.

\paragraph{Pooled throughput.}
As $B$ rises from 1 to 64, two-loop throughput grows $3.25\times$, from 276.63 to 898.75 tokens/s (Table~\ref{tab:batch}). LoopSpec scales by $4.51\times$ over the same range. LoopFlash achieves $5.32\times$ the throughput of AR at $B=1$ and $1.63\times$ at $B=64$.

\newpage
\paragraph{Choosing the draft depth.}
One loop gives the highest pooled throughput at $B=1,2,3$. Two loops lead at every tested limit from 4 to 64. Including admission and prefill leaves the fastest depth unchanged at each limit. We time each schedule once, so the 0.8\% margin at $B=3$ may vary across runs.

Figure~\ref{fig:batch}(b) reports the fastest fixed depth for each task and limit. Both code tasks favor two loops at $B=2$, while GSM8K still favors one at $B=4$. At $B=32$ and $64$, two loops lead on all five tasks.

\paragraph{Task-level speedups.}
Two-loop LoopFlash leads LoopSpec in 46 of 50 comparisons across tasks and limits. At $B=64$, MATH500 and BBH account for 78.3\% of LoopFlash decode time and yield speedups of $1.29\times$ and $1.58\times$, respectively. Throughput ratios are $1.21\times$ for HumanEval, $0.93\times$ for GSM8K and $0.94\times$ for \mbox{MBPP+}.

On GSM8K, LoopFlash commits nearly twice as many tokens per step as LoopSpec at both $B=16$ and $B=64$. The ratio of step times rises from $1.80\times$ to $2.13\times$, so relative throughput falls from $1.10\times$ to $0.93\times$.

\paragraph{Output agreement.}
All five configurations agree on the first token. At $B=64$, two-loop LoopFlash and AR produce identical BF16 sequences on 1,855 of 2,901 requests. For comparison, AR runs at $B=1$ and $64$ match on 1,832 requests. Appendix~\ref{app:generation} reports single-request task scores.

\twocolumn[{
\begin{minipage}{\textwidth}
\captionsetup{type=figure}
\centering\includegraphics[width=.96\textwidth]{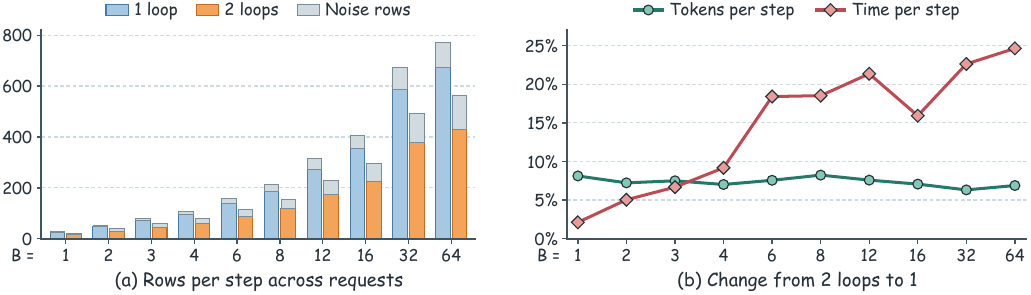}
\caption{One-loop and two-loop drafting under continuous batching on \mbox{Ouro-1.4B}. \textbf{(a)}~Mean live nodes and noise rows per step across active requests, before padding. \textbf{(b)}~Changes in committed tokens per step and step time from two loops to one.}
\label{fig:batchcost}
\end{minipage}\par\medskip
}]
\subsection{Why Do Two Loops Overtake One?}
\label{app:cost}
Across the ten limits, one-loop drafting commits 6.3--8.2\% more tokens per step than two-loop drafting. The step time penalty varies more widely, from 2.1\% at $B=1$ to 24.6\% at $B=64$ (Figure~\ref{fig:batchcost}(b)).

\paragraph{Work per step.}
Each step advances all active requests together. An earlier readout frees noise positions sooner but sends more candidates into verification. At $B=1$, switching from two loops to one reduces the mean number of noise rows from 4.69 to 3.41 and increases the mean number of live nodes from 15.03 to 23.70. Across all limits, one-loop drafting processes 36--38\% more rows per step before padding (Figure~\ref{fig:batchcost}(a)).

\paragraph{When does the balance shift?}
By Equation~\eqref{eq:throughput}, one loop is faster when the percentage gain in commits per step exceeds the percentage increase in step time. At $B=1$, commits rise by 8.1\% for 2.1\% more time. At $B=3$, the changes nearly balance (7.5\% vs.\ 6.7\%). At $B=4$, commits rise by 7.0\% but steps take 9.2\% longer, giving two loops higher throughput.

\paragraph{Larger batches.}
At $B=32$, switching to one loop raises commits per step from 45.87 to 48.77 and step time from 50.99 to 62.52\,ms. Two loops therefore deliver 15.3\% higher throughput.

The runtime pads ordinary and noise rows separately for CUDA graph replay. Including padding, one-loop drafting processes 20.52 rows per committed token at $B=32$, compared with 14.79 for two loops (Equation~\eqref{eq:batchrows}). Measured step times include attention, readout and scheduling.

\paragraph{Does a third loop help?}
Three loops outperform one at every tested limit from 6 onward. At $B=64$, moving from one loop to three cuts step time by 23.3\% while reducing commits per step by 17.9\%. Two loops still outperform three by 9.0\% and one by 16.6\%.

\newpage
\subsection{Why Does Throughput Level Off?}
\label{app:capacity}
Raising $B$ from 32 to 64 changes two-loop throughput by less than 0.1\% (899.62 vs.\ 898.75 tokens/s). The mean batch size rises from 25.06 to 28.58 requests. Two tasks illustrate why throughput levels off (Table~\ref{tab:occupancy}).

\begin{table}[!ht]
\caption{Active requests at $B=64$ with two-loop drafting. Percentages show steps with a full batch or admission blocked by the KV cache budget.}
\label{tab:occupancy}
\centering\footnotesize
\setlength{\tabcolsep}{2pt}
\begin{tabular*}{\columnwidth}{@{\extracolsep{\fill}}lrrrr@{}}
\toprule
Task & Mean & Peak & Full & Blocked\\
\midrule
GSM8K & 60.65 & 64 & 92.4\% & 0.0\%\\
MATH500 & 23.56 & 29 & 0.0\% & 85.4\%\\
BBH & 22.36 & 47 & 0.0\% & 73.0\%\\
HumanEval & 35.43 & 64 & 40.4\% & 0.0\%\\
MBPP+ & 34.75 & 64 & 47.4\% & 0.0\%\\
\midrule
Pooled & 28.58 & 64 & 14.1\% & 67.2\%\\
\bottomrule
\end{tabular*}
\end{table}

\paragraph{When the cache limits the batch.}
The scheduler reserves KV space for the prompt, output budget and candidate tree. At $B=64$, the next queued request cannot fit on 67.2\% of steps. Only 14.1\% of steps have 64 active requests.

MATH500 accounts for 6,704 of 11,114 steps and peaks at 29 active requests. Raising $B$ from 32 to 64 leaves its request and row counts unchanged at every step.

\paragraph{When the batch can grow.}
On GSM8K, the mean batch size grows from 31.01 to 60.65 requests. Commits per step rise by 96.2\% and step time by 93.0\%, a throughput gain of 1.7\%.

Across all tasks, commits per step rise by 14.0\% and step time by 14.1\%. Including admission and prefill gives 693.06 tokens/s at $B=32$ and 693.77 at $B=64$.

\paragraph{One depth across concurrency limits.}
For each fixed depth, we compare pooled throughput with the best at each limit in Table~\ref{tab:batch}. Our two-loop default stays within 5.6\% of the best at all ten limits. The largest gaps for one and three loops are 14.2\% and 15.1\%, respectively.

\twocolumn[{
\begin{minipage}{\textwidth}
\captionsetup{type=figure}
\centering\includegraphics[width=.96\textwidth]{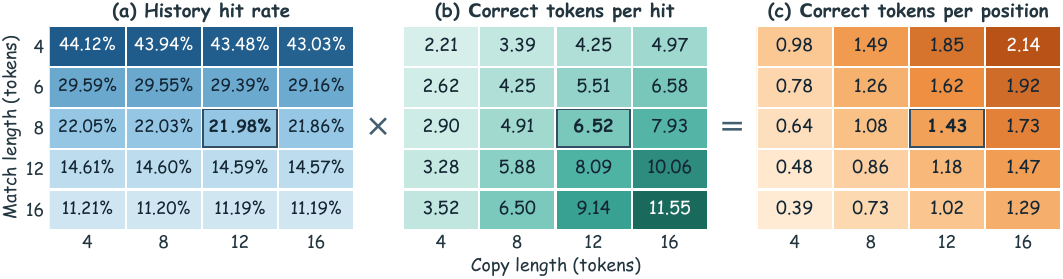}
\caption{History copy across 583,955 positions on \mbox{Ouro-1.4B}. \textbf{(a)}~Hit rate. \textbf{(b)}~Mean correct prefix length per hit. \textbf{(c)}~Mean correct prefix length per position, counting misses as zero. Boxes mark $(m,c)=(8,12)$.}
\label{fig:copycoverage}
\end{minipage}\par\medskip
\begin{minipage}{\textwidth}
\captionsetup{type=table}
\caption{History reuse on \mbox{Ouro-1.4B}. Prefix lengths compare drafts at the same history hits. Copy~8 counts only the first eight tokens of Copy~12. Throughput gains compare immediate with delayed copy across all requests (paired 95\% confidence intervals).}
\label{tab:admission}
\centering\small
\setlength{\tabcolsep}{3pt}
\begin{tabular*}{\linewidth}{@{\extracolsep{\fill}}lrrrrrr@{}}
\toprule
& & \multicolumn{3}{c}{Mean correct prefix length} & \multicolumn{2}{c}{Immediate vs.\ delayed copy}\\
\cmidrule(lr){3-5}\cmidrule(l){6-7}
Task & Hits & Self-draft 8 & Copy 8 & Copy 12 & Throughput gain & 95\% interval \\
\midrule
GSM8K     & 14,650 & 5.97 & 3.94 & 4.82 & $+2.6\%$ & $[+1.5,+3.6]\%$\\
MATH500   & 43,063 & 6.48 & 4.36 & 5.53 & $+3.2\%$ & $[+1.7,+4.8]\%$\\
BBH       & 43,408 & 6.66 & 4.65 & 6.11 & $+12.9\%$ & $[+10.9,+15.1]\%$\\
HumanEval & 21,573 & 6.70 & 7.30 & 10.69 & $+36.6\%$ & $[+32.6,+40.4]\%$\\
MBPP+     & 1,591  & 7.17 & 6.60 & 9.49 & $+1.8\%$ & $[-1.1,+6.1]\%$\\
\midrule
Pooled & 124,285 & 6.53 & 4.95 & 6.59 & $+5.6\%$ & $[+4.7,+6.6]\%$\\
\bottomrule
\end{tabular*}
\end{minipage}\par\medskip
}]
\section{History Reuse}
\label{app:admission}
\subsection{How Much of the Continuation Repeats?}
\label{app:copycoverage}
We replay 2,901 greedy responses from \mbox{Ouro-1.4B}. At each position, we search the history for the most recent occurrence of the $m$-token suffix followed by $c$ known tokens. We score each copy by the length of its longest common prefix with the remaining response. With misses scored as zero, the mean per position equals the hit rate times the mean per hit (Figure~\ref{fig:copycoverage}).

\paragraph{Match length.}
Longer matches mainly select more predictable continuations. With $c=12$, increasing $m$ from 8 to 12 raises the mean correct prefix length from 6.52 to 8.09 tokens per hit. The hit rate falls from 22.0\% to 14.6\%, so the mean per position drops from 1.43 to 1.18.

How much of this 1.57-token gain remains at the same positions? On 94.1\% of the 85,206 shared hits, both lookups copy from the same location. Increasing $m$ adds just 0.25 tokens per shared hit (7.84 to 8.09, Figure~\ref{fig:obscopy}(b)). The eight-token lookup covers 43,144 additional positions, averaging 3.92 correct tokens each.

\paragraph{Copy length.}
At $m=8$, doubling $c$ from 8 to 16 barely changes the hit rate (22.03\% to 21.86\%) but raises the mean per position from 1.08 to 1.73 tokens. Replay counts overlapping prefixes separately. During decoding, LoopFlash queries only scheduled anchors and verifies each candidate. Appendix~\ref{app:limits} measures the effect on throughput.

\newpage
\subsection{Why Does Earlier Verification Help?}
\label{app:matched}

\paragraph{Draft quality.}
Of 128,350 hits at $(m,c)=(8,12)$, 124,285 have a generated anchor and at least twelve reference tokens left. Copies average 6.59 consecutive matches on this subset and 6.52 overall. Over the first eight positions, self-drafting leads by 1.58 tokens (95\% CI $[1.47,1.69]$). Positions 9--12 add 1.64 matches per copy, bringing the mean difference to $+0.06$ tokens for copying (95\% CI $[-0.14,0.26]$, 2,000 paired bootstrap samples of requests within tasks).

\paragraph{Verification timing.}
We fix the lookup rule and node budget. Immediate copy starts verification alongside the anchor. Delayed copy waits two steps to match self-drafting. In 2,983 of 27,725 cases (10.8\%), the decoder prunes the anchor during this wait. We pair requests on the same GPU, rotate policy order across GPUs and resample 4,000 times within each task and GPU.

Relative to self-drafting alone, delayed copy delivers $0.997\times$ throughput (95\% CI $[0.991,1.004]$), while immediate copy gains 5.3\% (Section~\ref{sec:routes}). Switching from delayed to immediate copy raises commits per step by 6.4\% and step time by 0.8\%. Throughput rises by 5.6\% overall (Table~\ref{tab:admission}) and 6.5\% on the 2,264 requests with identical outputs.

BBH illustrates why timing matters. Copies match 6.11 consecutive tokens per hit, compared with 6.66 for self-drafts. Yet immediate copy raises throughput by 12.5\% over self-drafting alone and by 12.9\% over delayed copy.

\twocolumn[{
\begin{minipage}{\textwidth}
\captionsetup{type=figure}
\centering\includegraphics[width=\textwidth]{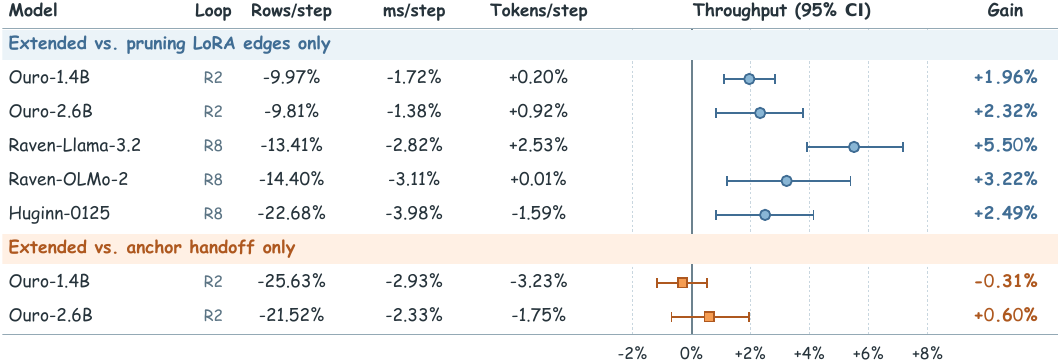}
\caption{Changes with extended pruning relative to basic pruning (blue) and handoff alone on Ouro (orange). Error bars show paired 95\% confidence intervals for changes in pooled throughput.}
\label{fig:pruning}
\end{minipage}\par\medskip
}]
\section{Feedback from the Second Proposal}
\label{app:feedback}
After its second proposal, a parent has two loops left on Ouro and 24 on Raven and Huginn. Handoff redirects drafting while keeping both candidates for verification. Pruning stops work on a conflicting subtree. If the final loop selects a pruned token, LoopFlash can recreate its node.

\subsection{Why Keep the Original Candidate on Ouro?}
\label{app:handoff}
In Figure~\ref{fig:framework}(c), the parent proposes \emph{Lyon} at R1 and \emph{Paris} at R2. By then, \emph{Lyon} has completed one of two drafting loops. If \emph{Paris} takes the draft slot, LoopFlash discards only the seven noise states attached to \emph{Lyon}. Otherwise, \emph{Lyon} can finish drafting.

On \mbox{Ouro-1.4B}, R1 and R2 disagree 22,821 times while the R1 child is drafting. Of these conflicts, 8,825 lead to handoff (Appendix~\ref{app:training}). Table~\ref{tab:feedback} scores cases where the parent's R4 prediction determines the next output token.

\begin{table}[!ht]
\centering
\caption{R4 decisions when R1 and R2 disagree during drafting on \mbox{Ouro-1.4B}. Percentages refer to verified cases in each row.}
\label{tab:feedback}
\footnotesize\setlength{\tabcolsep}{2pt}
\begin{tabular*}{\columnwidth}{@{\extracolsep{\fill}}lrrrrr@{}}
\toprule
Event & Total & Verified & R2 & R1 & Neither\\
\midrule
All conflicts & 22,821 & 19,139 & 80.6\% & 7.9\% & 11.5\%\\
With handoff & 8,825 & 7,665 & 70.0\% & 9.2\% & 20.8\%\\
\bottomrule
\end{tabular*}
\end{table}

Among 7,665 verified handoffs, R4 selects the R2 candidate 7.6 times as often as the R1 candidate (5,364 vs.\ 704). It selects a third token in 1,597 cases. Handoff therefore directs drafting to the more likely branch while preserving the R1 child's progress in the 9.2\% of cases where R4 selects it.

\paragraph{Throughput.}
On \mbox{Ouro-1.4B} with both drafting routes enabled, handoff reduces noise rows per step by 12.4\%. Steps take 0.9\% less time and commit 1.1\% more tokens, raising pooled throughput by 2.0\% (Table~\ref{tab:ablation}).

\newpage
\subsection{When Does Pruning Improve Throughput?}
\label{app:pruning}

Basic pruning checks only children proposed by a learned draft. Extended pruning also checks native and copied children at least two positions ahead of the root. We pair runs by request and GPU (2,901 requests per model, 4,000 bootstrap draws stratified by task and GPU).

\paragraph{Ouro.}
Both variants prune before handoff. Extended pruning outperforms basic pruning (Figure~\ref{fig:pruning}, blue). Relative to handoff alone (orange), it shortens steps by 2.33--2.93\% but reduces commits per step by 1.75--3.23\%. Throughput changes by $-0.31\%$ on \mbox{Ouro-1.4B} and $+0.60\%$ on \mbox{Ouro-2.6B}. Both 95\% intervals include zero, so we retain handoff alone.

\paragraph{Raven and Huginn.}
Extended pruning improves throughput over basic pruning in all 15 model--task pairs. Rows per step fall by 13.4--22.7\% and step time by 2.82--3.98\%, raising pooled throughput by 2.49--5.50\%. We check the additional R8 pruning decisions when the parent reaches R32. The final loop selects 5.6--7.6\% of these pruned children.

\begin{table}[!ht]
\centering
\caption{Pooled throughput (tokens/s) by history lookup rule and R8 pruning policy on \mbox{Raven-Llama-3.2}.}
\label{tab:tiers}
\small
\begin{tabular*}{\columnwidth}{@{\extracolsep{\fill}}lrr@{}}
\toprule
Lookup rule & Basic & Extended\\
\midrule
12/20 only & 320.74 & 339.11\\
24/32 $\to$ 12/20 & 324.97 & 339.79\\
24/32 $\to$ 12/20 $\to$ consensus & 324.49 & 341.02\\
\bottomrule
\end{tabular*}
\end{table}

\paragraph{History lookup.}
In a separate run (Table~\ref{tab:tiers}), we try 24/32 before 12/20, then add a consensus fallback that copies six to eight successors shared by two disjoint eight-token matches. Extended pruning gains 4.56--5.73\% over basic pruning. With extended pruning, adding both tiers to 12/20 yields $+0.56\%$ (95\% CI $[-0.35,+1.45]\%$). We use 12/20 on all three 32-loop models.

\twocolumn[{
\begin{minipage}{\textwidth}
\captionsetup{type=figure}
\centering\includegraphics[width=.88\linewidth]{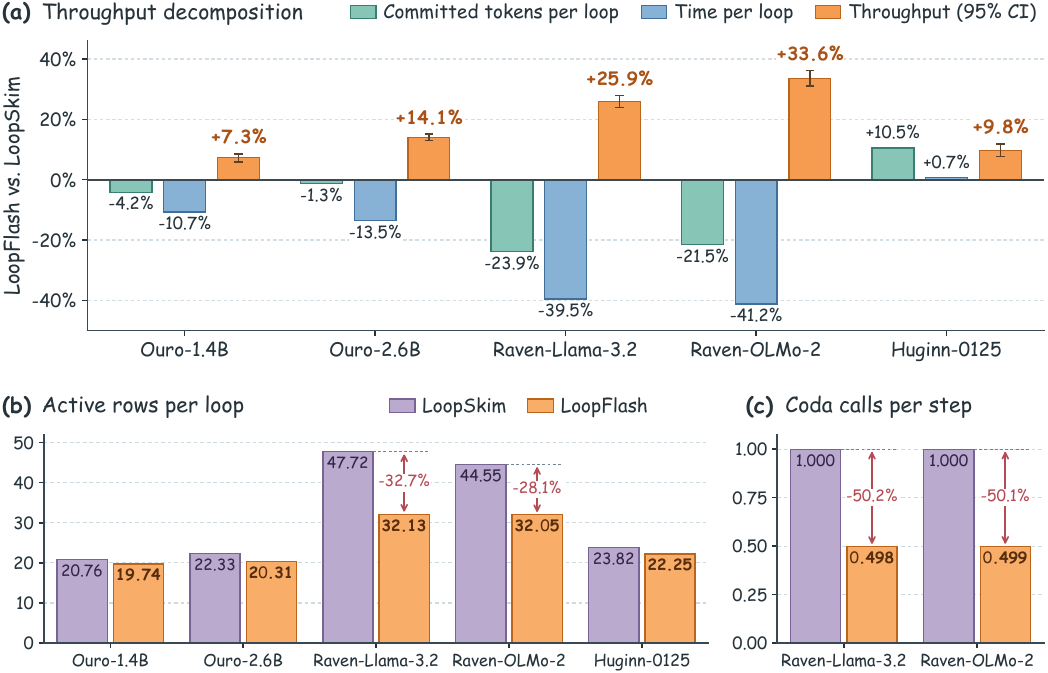}
\caption{LoopFlash versus the learned-head variant of LoopSkim. \textbf{(a)}~Changes relative to LoopSkim (five-task geometric means), with paired 95\% confidence intervals for throughput. \textbf{(b)}~Active rows per loop. \textbf{(c)}~Coda calls per two-loop step on Raven.}
\label{fig:skim_comparison}
\end{minipage}\par\medskip
}]

\section{Understanding the Speedup over LoopSkim}
\label{app:loopskim}

LoopFlash achieves higher throughput than our reproduction of LoopSkim with its learned head on 22 of 25 model--task pairs (Table~\ref{tab:main}). In 15 of these cases, including all ten on Raven, LoopFlash commits fewer tokens per loop but reduces the time per loop by a larger fraction.

\subsection{Throughput Decomposition}
\label{app:skim-throughput}
A scheduling step can span different numbers of loops. On \mbox{Huginn-0125}, for example, LoopSkim advances eight loops per step and LoopFlash advances two. We therefore count each pass through the recurrent block as one loop, regardless of how many positions advance together. For each task, we divide total commits and total decode time by the number of loops. Time per loop includes scheduling, drafting and verification.

Let $\delta_C$ and $\delta_\tau$ denote the fractional changes in commits per loop and time per loop from LoopSkim to LoopFlash. By Equation~\eqref{eq:throughput}, the throughput gain is
\[
  \frac{T_{\mathrm{LoopFlash}}}{T_{\mathrm{LoopSkim}}}-1
  =\frac{1+\delta_C}{1+\delta_\tau}-1
  =\frac{\delta_C-\delta_\tau}{1+\delta_\tau}.
\]
Thus throughput rises whenever $\delta_C>\delta_\tau$. The identity also holds across tasks when we take the geometric mean of each ratio before computing the change (Figure~\ref{fig:skim_comparison}(a), Table~\ref{tab:skim_ci}).

\begin{table}[!b]
\centering
\caption{Throughput gains over LoopSkim with the decoding policies in Table~\ref{tab:main}.}
\label{tab:skim_ci}
\footnotesize
\setlength{\tabcolsep}{3pt}
\begin{tabular*}{\columnwidth}{@{\extracolsep{\fill}}lrr@{}}
\toprule
Model & Gain (\%) & 95\% CI (\%) \\
\midrule
Ouro-1.4B & 7.3 & [5.9, 8.6] \\
Ouro-2.6B & 14.1 & [13.0, 15.2] \\
Raven-Llama-3.2 & 25.9 & [24.0, 27.9] \\
Raven-OLMo-2 & 33.6 & [31.0, 36.2] \\
Huginn-0125 & 9.8 & [7.7, 11.9] \\
\bottomrule
\end{tabular*}
\end{table}

\paragraph{Less time per loop on Ouro and Raven.}
On \mbox{Raven-OLMo-2}, LoopFlash commits 21.5\% fewer tokens per loop, so generating the same number of tokens takes 27.4\% more loops. Each loop takes 41.2\% less time. Together these changes reduce geometric mean decoding time by 25.1\% and raise throughput by 33.6\%. On Raven-Llama-3.2, a 39.5\% reduction in time per loop likewise outweighs a 23.9\% drop in commits per loop.

Both Ouro models follow the same pattern on average. On individual tasks, the balance can reverse. On MATH500 with \mbox{Ouro-1.4B}, time per loop falls by 10.7\% but commits per loop fall by 14.1\%, reducing throughput by 3.8\%.

\paragraph{More commits per loop on \mbox{Huginn-0125}.}
LoopFlash commits 10.5\% more tokens per loop for a 0.7\% increase in time per loop, raising throughput by 9.8\%. On HumanEval, commits per loop rise by 34.2\% and time per loop by 3.7\%, a throughput gain of 29.4\%.

\twocolumn[{
\begin{minipage}{\textwidth}
\captionsetup{type=table}
\caption{Throughput gains with routing fixed during the final runtime optimizations. Brackets give paired 95\% confidence intervals.}
\label{tab:skim-runtime}
\centering
\renewcommand{\arraystretch}{1.10}
\setlength{\tabcolsep}{5pt}
\begin{tabular*}{\linewidth}{@{\extracolsep{\fill}}lccc@{}}
\toprule
 & \multicolumn{2}{c}{Gain over LoopSkim (\%)} & Gain from optimization (\%) \\
\cmidrule(lr){2-3}\cmidrule(l){4-4}
\raisebox{1.03em}[0pt][0pt]{Model} & Before optimization & After optimization & After vs.\ before \\
\midrule
Ouro-1.4B       & 6.01 [4.75, 7.24]    & 7.28 [5.93, 8.62]    & 1.20 [0.38, 2.02] \\
Ouro-2.6B       & 13.13 [12.04, 14.26] & 14.05 [12.97, 15.18] & 0.81 [0.43, 1.18] \\
Raven-Llama-3.2 & 18.79 [17.10, 20.50] & 25.83 [23.89, 27.82] & 5.93 [5.20, 6.66] \\
Raven-OLMo-2    & 23.66 [21.49, 25.79] & 29.28 [26.96, 31.59] & 4.54 [3.82, 5.29] \\
Huginn-0125     & 3.78 [1.23, 6.83]    & 7.55 [4.95, 10.66]   & 3.64 [3.39, 3.90] \\
\bottomrule
\end{tabular*}
\end{minipage}\par\medskip
}]

\subsection{Computational Cost}
\label{app:skim-cost}
\paragraph{How many positions advance together?}
On a history hit, our LoopSkim implementation advances both the copied chain and the learned head's predictions through the recurrent block. It uses shallow predictions to select the longer matching prefix. LoopFlash chooses the draft source before advancing either chain. A hit sends the copy directly into verification and requires no noise positions for that anchor.

Figure~\ref{fig:skim_comparison}(b) averages active rows per loop over all 2,901 requests per model, including noise positions and excluding padding. On Raven-Llama-3.2, LoopFlash processes 29.33 ordinary rows and 2.80 noise rows per loop. The total of 32.13 is 32.7\% below LoopSkim's 47.72. On \mbox{Raven-OLMo-2}, the reduction is 28.1\%.

\paragraph{When does the coda run?}
Each Raven step spans two loops. LoopSkim checks new chains at R2 and runs the coda once per step. LoopFlash aligns draft readout at R4 with native proposals at R4 and R8 and verification at R32. For example, a child proposed at step~2 reaches R4 at step~4, when its parent reaches R8. Both share one coda call.

In the R4 runs in Appendix~\ref{app:full-depth}, all readouts fall on even steps. LoopFlash averages 0.498 and 0.499 coda calls per step on Raven-Llama-3.2 and Raven-OLMo-2, respectively (Figure~\ref{fig:skim_comparison}(c)). These runs match the output tokens and step counts of Table~\ref{tab:main} on every request.

\paragraph{Work per committed token.}
Do the savings persist over a full response? On Raven-Llama-3.2, LoopFlash takes 429,454 steps to commit 653,072 timed tokens, compared with 327,517 steps for LoopSkim. Counting both loops per step gives 42.26 active rows per committed token for LoopFlash and 47.86 for LoopSkim. Even with the extra steps, LoopFlash processes 11.7\% fewer active rows and makes 34.7\% fewer coda calls per token. On \mbox{Raven-OLMo-2}, the reductions are 9.9\% and 37.6\%, respectively.

On \mbox{Ouro-1.4B}, LoopFlash spends less time per token despite processing more active rows per token (10.86 vs.\ 10.38). Row counts alone cannot isolate the time saved by each scheduling choice (Appendix~\ref{app:replay}).

\paragraph{Implications for batching.}
\label{app:skim-batching}
On \mbox{Ouro-1.4B}, one-loop drafting commits more tokens per step than two-loop drafting, but the extra rows become costly enough for two loops to overtake one at $B=4$ (Appendix~\ref{app:cost}). The Raven row counts in Figure~\ref{fig:skim_comparison}(b) describe single requests. The schedule itself can change under batching. For example, \citet[Appendix~C.9]{loopskim} shorten drafts and increase the number of loops per step at higher concurrency on Raven-Llama.

\subsection{Impact of Runtime Optimizations}
\label{app:skim-runtime}
Before the last round of runtime optimizations (Appendix~\ref{app:implementations}), LoopFlash leads LoopSkim by 3.78\%--23.66\% across models (Table~\ref{tab:skim-runtime}). All five paired 95\% intervals lie above zero. The optimizations raise throughput by a further 0.81\%--5.93\%. Both versions outperform LoopSkim on the same 22 of 25 model--task pairs.

We fix the routing policy and attention kernels for each model. Both comparisons use the same LoopSkim timings and the 10,000 paired bootstrap draws from Table~\ref{tab:skim_ci}. The two versions produce identical tokens and scheduling counts on all 14,505 requests.

Table~\ref{tab:main} reuses the optimized Ouro timings. For the 32-loop models we measured throughput again after reducing the number of copy tiers from three to one on Raven-Llama-3.2 and extending R8 pruning on Raven-OLMo-2 and \mbox{Huginn-0125}. Table~\ref{tab:skim_ci} reports the gains with these final policies.

\subsection{Training Data and the Choice of LoopSkim Head}
\label{app:skim-training}
LoopFlash uses one adapter per model trained on five sources, including BBH. In Table~\ref{tab:main}, we follow \citet[Appendix~A.1]{loopskim} and use LoopSkim's five-source \emph{mixed head} on all tasks except BBH. Since BBH has no official training split, we use a separate LoopSkim head trained without BBH for this task. Does the choice of head change which method is faster across the five tasks?

\twocolumn[{
\begin{minipage}{\textwidth}
\captionsetup{type=table}
\centering
\caption{Training trajectories and anchor draws for LoopFlash and LoopSkim's mixed head. The last two columns compare anchor draws across all sources and across the four sources other than BBH.}
\label{tab:skim-training}
\small
\setlength{\tabcolsep}{2pt}
\renewcommand{\arraystretch}{1.09}
\begin{tabular*}{\linewidth}{@{\extracolsep{\fill}}lcccccccc@{}}
\toprule
 & \multicolumn{2}{c}{Training trajectories} & \multicolumn{2}{c}{BBH subset} & \multicolumn{2}{c}{Anchor draws (M)} & \multicolumn{2}{c}{LoopSkim / LoopFlash}\\
\cmidrule(lr){2-3}\cmidrule(lr){4-5}\cmidrule(lr){6-7}\cmidrule(l){8-9}
\raisebox{1.02em}[0pt][0pt]{Model} & LoopFlash & LoopSkim & LoopFlash & LoopSkim & LoopFlash & LoopSkim & All sources & Non-BBH\\
\midrule
Ouro-1.4B       & 7,478 & 9,005 &   799 & 2,025 & 2.753 & 4.096 & $1.49\times$ & $1.29\times$\\
Ouro-2.6B       & 7,465 & 9,001 &   796 & 2,025 & 2.868 & 4.096 & $1.43\times$ & $1.24\times$\\
Raven-Llama-3.2 & 7,897 & 9,002 & 1,042 & 2,025 & 1.644 & 4.096 & $2.49\times$ & $2.22\times$\\
Raven-OLMo-2    & 7,798 & 7,798 & 1,002 & 1,002 & 1.997 & 4.096 & $2.05\times$ & $2.05\times$\\
Huginn-0125     & 7,415 & 7,415 &   702 &   702 & 2.729 & 4.096 & $1.50\times$ & $1.50\times$\\
\bottomrule
\end{tabular*}
\end{minipage}\par\medskip
\begin{minipage}{\textwidth}
\captionsetup{type=table}
\centering
\caption{BBH throughput (tokens/s) and geometric mean throughput gains over LoopSkim. On BBH, LoopSkim uses a head trained without BBH (Default) or with BBH (Mixed). The last column excludes BBH from evaluation.}
\label{tab:skim-bbh}
\small
\renewcommand{\arraystretch}{1.09}
\setlength{\tabcolsep}{2pt}
\begin{tabular*}{\linewidth}{@{\extracolsep{\fill}}lccccccc@{}}
\toprule
 & \multicolumn{3}{c}{LoopSkim on BBH} & LoopFlash & \multicolumn{3}{c}{LoopFlash gain over LoopSkim (\%)}\\
\cmidrule(lr){2-4}\cmidrule(l){6-8}
\raisebox{1.02em}[0pt][0pt]{Model} & Default & Mixed & Gain (\%) & on BBH & Default & Mixed [95\% CI] & Excl.\ BBH\\
\midrule
Ouro-1.4B       & 279.18 & 340.62 & 22.01 & 315.43 &  7.28 &  3.10 [1.77, 4.37]   &  5.90\\
Ouro-2.6B       & 157.38 & 196.10 & 24.60 & 184.34 & 14.05 &  9.14 [8.09, 10.24]  & 13.29\\
Raven-Llama-3.2 & 267.16 & 322.59 & 20.75 & 336.65 & 25.86 & 21.20 [19.38, 23.07] & 25.82\\
Raven-OLMo-2    & 167.26 & 181.94 &  8.78 & 237.78 & 33.57 & 31.34 [28.68, 34.04] & 31.51\\
Huginn-0125     &  43.31 &  47.22 &  9.04 &  42.95 &  9.77 &  7.89 [5.91, 9.96]   & 12.59\\
\midrule
Geometric mean  & --- & --- & --- & --- & 17.69 & \textbf{14.08} [13.27, 14.96] & 17.45\\
\bottomrule
\end{tabular*}
\end{minipage}\par\medskip
}]

\paragraph{Training trajectories and anchors.}
Each training trajectory pairs a prompt with the target model's greedy continuation. The two methods use identical trajectories on Raven-OLMo-2 and \mbox{Huginn-0125}. On both Ouro models and Raven-Llama-3.2, the LoopSkim mixed head uses more trajectories (Table~\ref{tab:skim-training}). We verified that the 540 BBH evaluation IDs are disjoint from both methods' training and development IDs.

We count one anchor draw each time a drafter samples a position, including repeats. Following \citet[Appendix~A.2]{loopskim}, we train each LoopSkim head for 16,000 updates with 256 anchors per update. Each head thus receives 4,096,000 draws, \mbox{$1.43$--$2.49\times$} the number used to reach the selected LoopFlash checkpoints (Table~\ref{tab:config}).

The difference persists outside BBH. LoopSkim samples trajectories uniformly, so each source's expected share of draws equals its share of training trajectories. Across GSM8K, MATH, Code Alpaca and UltraChat, the mixed head draws \mbox{$1.24$--$2.22\times$} as many anchors as LoopFlash in expectation. This ordering holds for each of the four sources on every model. The computational cost per draw varies by method.

\newpage
\paragraph{Changing the head on BBH.}
We rerun LoopSkim with its mixed head on all 2,700 BBH requests, keeping the input tokens, output lengths, GPU assignments and decoding settings fixed. We reuse the timings for the other four tasks and all LoopFlash timings.

The mixed head raises LoopSkim's BBH throughput by 8.78\%--24.60\%, putting it ahead on BBH for both Ouro models and \mbox{Huginn-0125} (Table~\ref{tab:skim-bbh}). Against this version of LoopSkim, LoopFlash is faster on 20 of 25 model--task pairs and achieves higher five-task geometric mean throughput on every model. All five paired 95\% intervals for the gain lie above zero.

\paragraph{Matched training trajectories.}
For two models, we train the LoopFlash adapter and LoopSkim's mixed head on identical prompts and target-generated continuations. We count anchor draws up to the checkpoints used for evaluation. On Raven-OLMo-2, LoopFlash achieves 31.34\% higher geometric mean throughput across the five tasks with 48.8\% as many anchor draws as LoopSkim. On \mbox{Huginn-0125}, the gain is 7.89\% with 66.6\% as many draws.

\paragraph{How much does BBH affect the overall comparison?}
Using the mixed head on every task reduces the geometric mean gain across models from 17.69\% to 14.08\% (paired 95\% CI 13.27\%--14.96\%). Excluding BBH from evaluation gives a gain of 17.45\% across the other four tasks, with LoopFlash faster on 18 of 20 model--task pairs.

\twocolumn[{
\begin{minipage}{\textwidth}
\captionsetup{type=table}
\caption{Task scores under natural stopping. $\Delta$ is the pooled difference in percentage points (LoopFlash minus AR), computed before rounding. Outcome agreement is the percentage of pairs in which both responses pass or both fail.}
\label{tab:generation-scores}
\centering\includegraphics[width=\linewidth]{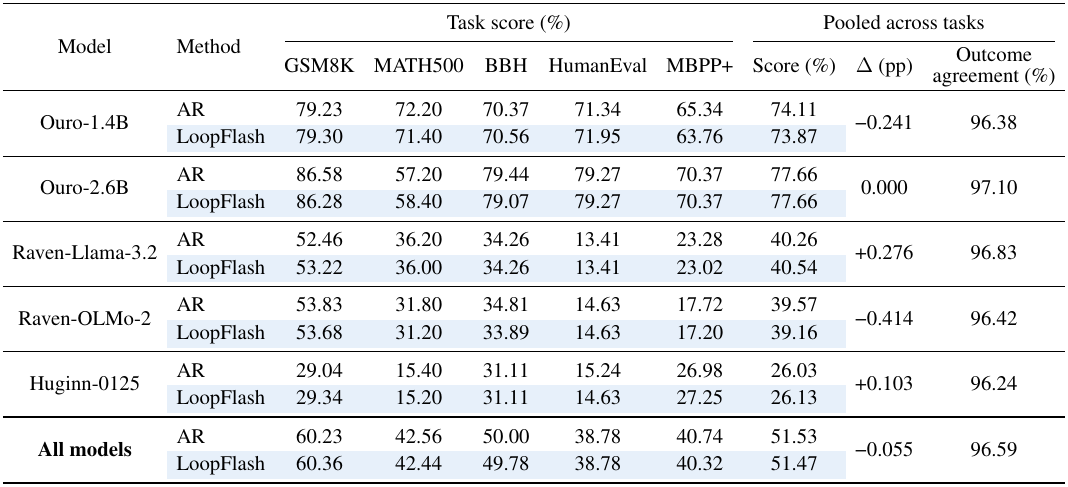}
\end{minipage}\par\medskip
}]

\section{Generation Quality}
\label{app:generation}
\newcommand{\fpChecked}{4,379}
\newcommand{\fpEqual}{4,379}
\newcommand{\fpFlips}{494}
\newcommand{\fpFlipsEqual}{494}
Under natural stopping, the pooled task scores of LoopFlash and AR differ by less than half a percentage point on each of the five models. LoopFlash retains a geometric mean speedup of $5.62$--$13.02\times$ over AR.

\subsection{How Much Do Task Scores Change?}
\label{app:generation-scores}
\paragraph{Paired evaluation.}
On each model, we run both decoders once on the same 2,901 tokenized prompts as in Table~\ref{tab:main}, using greedy decoding in BF16. Each decoder stops independently at the first EOS token, task-specific stop string or length limit. The limits are 512 tokens for GSM8K, 2,048 for MATH500 and 1,024 for the other tasks. We score all 14,505 pairs, including responses that reach the limit.

We check for an exact match after normalizing the last number on GSM8K or extracting the answer after \emph{the answer is} on BBH. Math-Verify (v0.9.0) checks mathematical equivalence on MATH500. Failed extractions count as errors. For code, we report pass@1 on the original HumanEval tests and extended MBPP+ tests, without repair or resampling.

\paragraph{Task scores.}
LoopFlash solves 7,466 cases (51.47\%) and AR solves 7,474 (51.53\%), a difference of $-0.055$ percentage points (Table~\ref{tab:generation-scores}). The paired 95\% bootstrap interval is $[-0.358,+0.241]$ points. We resample prompts within each task 20,000 times, keeping both decoders and all five models together for each prompt.

The pooled score weights each model--prompt pair equally. Giving equal weight to the 25 model--task pairs instead yields a difference of $-0.126$ points (95\% CI $[-0.431,+0.182]$). Both intervals include zero and fall within $\pm 0.5$ percentage points.

Scores differ by less than one percentage point in 23 of 25 model--task pairs. The two larger differences each amount to six problems. On MATH500 with \mbox{Ouro-2.6B}, LoopFlash alone solves 23 problems and AR alone solves 17. On MBPP+ with \mbox{Ouro-1.4B}, all six disagreements favor AR. When we rerun these 46 cases in FP32, the two decoders produce identical token sequences in every case (Appendix~\ref{app:generation-precision}).

\paragraph{Sensitivity to length limits.}
AR reaches the limit on 826 responses and LoopFlash on 830. Restricting the comparison to the 13,525 pairs where both stop before the limit changes the pooled difference from $-0.055$ to $-0.067$ percentage points.

\subsection{Do the Decoders Solve the Same Problems?}
\label{app:generation-outcomes}
AR and LoopFlash both pass or both fail in 14,011 of 14,505 cases (96.59\%). Of the remaining 494, AR alone solves 251 and LoopFlash alone solves 243. The net difference is eight problems.

The two decoders produce different token sequences in 30.19\% of cases, yet only 3.41\% of all pairs differ in correctness (Figure~\ref{fig:generation-outcomes}(a)). Among the 4,379 pairs with different sequences, both pass in 1,582 cases and both fail in 2,303 (Figure~\ref{fig:generation-outcomes}(b)). Thus 88.72\% retain the same outcome. This fraction ranges from 88.27\% to 88.99\% across models.

\twocolumn[{
\begin{minipage}{\textwidth}
\captionsetup{type=figure}
\centering\includegraphics[width=.93\linewidth]{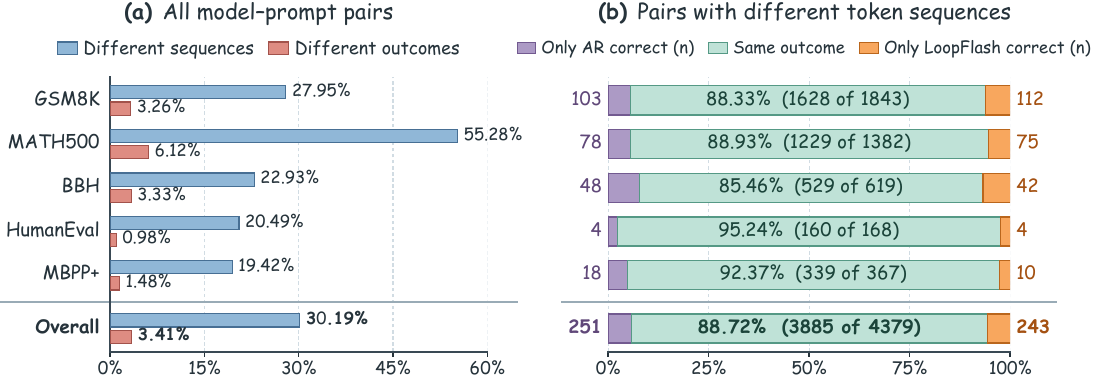}
\caption{AR and LoopFlash in BF16, pooled across five models. \textbf{(a)}~Sequence and outcome differences among all pairs. \textbf{(b)}~Outcomes among pairs with different token sequences.}
\label{fig:generation-outcomes}
\end{minipage}\par\medskip
}]

\paragraph{Variation across tasks.}
On HumanEval, both decoders score 38.78\%. They solve 314 of 820 cases in common, and each solves four more that the other misses. MATH500 has the highest rates of sequence divergence (55.28\%) and outcome disagreement (6.12\%). Of the 153 cases with different outcomes, AR alone solves 78 and LoopFlash alone solves 75. This leaves a gap of 0.12 percentage points (42.56\% vs.\ 42.44\%).

\paragraph{Do the answers themselves agree?}
For GSM8K and BBH, we also compare the final answers when the sequences differ and both answers can be extracted. They match in 1,259 of 1,842 cases on GSM8K (68.35\%) and 355 of 522 on BBH (68.01\%).

\subsection{Does Higher Precision Restore Agreement?}
\label{app:generation-precision}
With identical arithmetic, initial states and tie breaking, full-depth verification recovers the greedy AR sequence (Appendix~\ref{app:training}). LoopFlash batches positions across branches. This can change the order of floating-point operations and, when logits are close, the next token.

\paragraph{Rerunning both decoders.}
We compare token IDs including stop tokens. Removing stop markers leaves identical text in only 49 of the 4,379 divergent pairs. We rerun both decoders on all 4,379 cases from the original prompts, using FP32 weights and KV caches with TF32 disabled. We keep the checkpoints, stopping rules and draft policy fixed.

\begin{table}[!ht]
\centering
\caption{BF16 sequence mismatches and exact matches after rerunning the same pairs in FP32.}
\label{tab:generation-precision}
\includegraphics[width=\columnwidth]{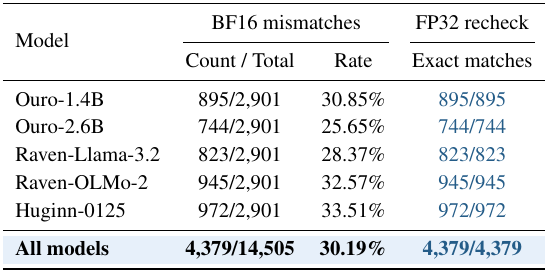}
\end{table}

Across the five models, AR and LoopFlash produce identical token sequences in FP32 for all \fpChecked{} pairs that differed in BF16 (Table~\ref{tab:generation-precision}). This includes all \fpFlips{} cases in which only one decoder passed in BF16.

\newpage
\paragraph{Which BF16 prediction matches FP32?}
Of the 4,379 common FP32 sequences, 1,203 exactly match the BF16 output of AR, 1,099 match that of LoopFlash and 2,077 match neither. To compare individual predictions in the same context, we locate the first token where the BF16 decoders disagree. In 3,479 pairs, all four runs share the prefix up to that point. In the remaining 900, the FP32 sequence has already diverged from the shared BF16 prefix.

On these 3,479 shared prefixes (Figure~\ref{fig:generation-divergence}(a)), FP32 selects the BF16 AR token in 1,812 cases (52.08\%), the BF16 LoopFlash token in 1,642 (47.20\%) and a third token in 25 (0.72\%). The share matching AR ranges from 49.42\% to 51.30\% on the four Ouro and Raven models and reaches 56.59\% on \mbox{Huginn-0125}.

Both BF16 decoders sometimes depart from the common FP32 prediction. Restoring agreement in FP32 is consistent with sensitivity to numerical precision. Some kernels also change in FP32, so the reruns cannot isolate the effect of rounding alone.

\twocolumn[{
\begin{minipage}{\textwidth}
\captionsetup{type=figure}
\centering\includegraphics[width=\linewidth]{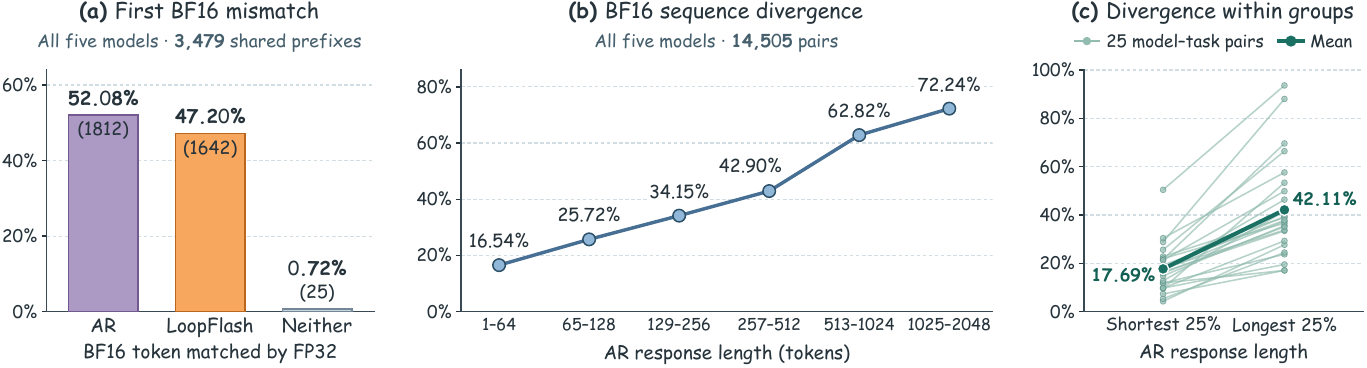}
\caption{\textbf{(a)}~FP32 predictions at the first BF16 mismatch on prefixes shared by all four runs. \textbf{(b)}~BF16 sequence divergence by AR output length. \textbf{(c)}~Divergence in the shortest and longest quartiles of each model--task pair.}
\label{fig:generation-divergence}
\end{minipage}\par\medskip
\begin{minipage}{\textwidth}
\captionsetup{type=table}
\caption{LoopFlash throughput relative to AR at matched output lengths (Table~\ref{tab:main}) and under natural stopping.}
\label{tab:generation-speed}
\centering\includegraphics[width=.96\linewidth]{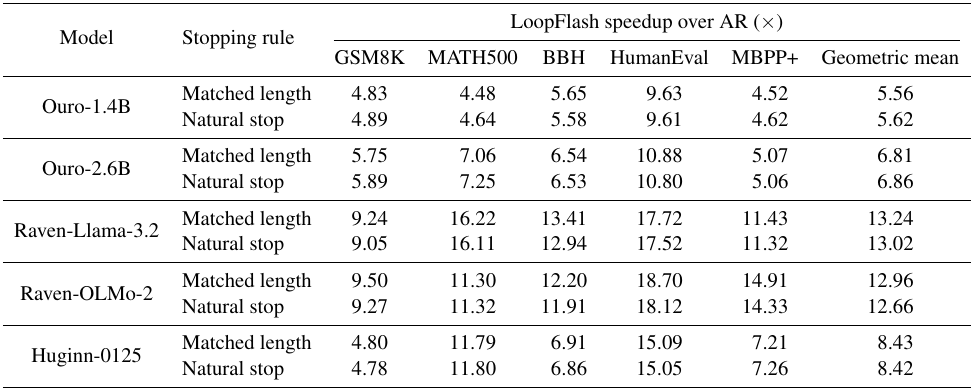}
\end{minipage}\par\medskip
}]

\paragraph{Response length.}
AR and LoopFlash agree on the first token in every BF16 pair. Among pairs that diverge, the median first mismatch occurs at token 48. The share of responses with at least one mismatch rises from 16.54\% for AR outputs of 1--64 tokens to 72.24\% for 1,025--2,048 tokens (Figure~\ref{fig:generation-divergence}(b)).

Only MATH500 allows more than 1,024 tokens. To compare lengths within the same task, we rank responses by AR length separately for each model--task pair. In all 25 groups, divergence is more frequent in the longest quartile than in the shortest. The mean rates across groups are 42.11\% and 17.69\%, respectively (Figure~\ref{fig:generation-divergence}(c)).

The same pattern holds in all 25 groups when we rank by LoopFlash length. Longer responses offer more opportunities for a mismatch, and a mismatch can itself change when generation stops.

\newpage

\subsection{Does Natural Stopping Change the Speedup?}
\label{app:generation-speed}
The five-task geometric mean speedup over AR ranges from $5.56\times$ to $13.24\times$ at matched lengths and from $5.62\times$ to $13.02\times$ under natural stopping (Table~\ref{tab:generation-speed}). The largest relative change is 2.34\% on Raven-OLMo-2. All 25 task-level speedups stay within 4\% of their matched-length values.

At matched lengths, token counts cancel in the throughput ratio (Equation~\eqref{eq:task}). Under natural stopping, we divide each decoder's own token count by its decode time, measuring both after the first token. We then take the geometric mean of the five task speedups. The two protocols were timed separately, so small differences can also reflect run-to-run variation.

Including the first token of each response, LoopFlash generates 0.21\% more tokens than AR (3,094,367 vs.\ 3,088,013). Total decoding time after the first token falls by 88.22\%, from 52.82 to 6.22 hours.

\twocolumn[{
\begin{minipage}{\textwidth}
\captionsetup{type=figure}
\centering\includegraphics[width=.96\textwidth]{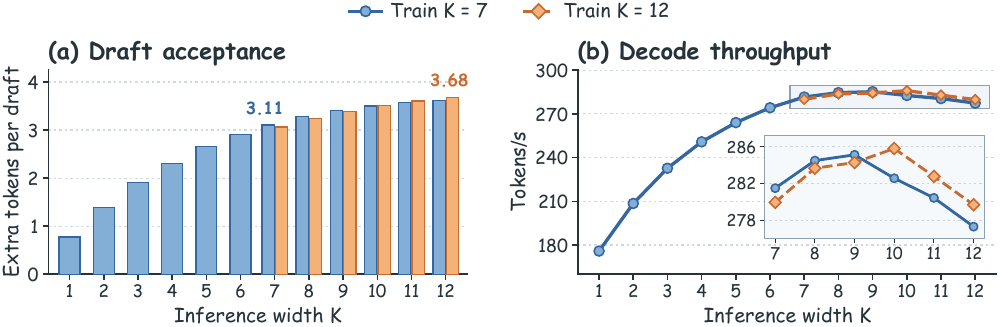}
\caption{Draft width during training and inference on \mbox{Ouro-1.4B}. \textbf{(a)}~Mean extra tokens accepted per completed draft. \textbf{(b)}~Pooled throughput, with an inset for inference widths 7--12.}
\label{fig:sweepwidth}
\end{minipage}\par\medskip
}]
\section{Hyperparameter Sensitivity}
\label{app:sensitivity}

We use $K=7$ noise positions and LoRA rank 64 across all five models. On \mbox{Ouro-1.4B}, tuning either alone improves throughput by at most 1.9\% in our sweeps. A single draft anchor gives the highest throughput on every task.

We use the 2,901 requests and fixed output lengths of Table~\ref{tab:main}, decoding greedily one request at a time. All sweeps use the same runtime, before the optimizations in Appendix~\ref{app:implementations}. The default achieves 281.5 tokens/s pooled across tasks. Paired 95\% intervals use 2,000 bootstrap samples stratified by task.

\subsection{How Wide Should the Draft Be?}
The anchor and $K$ noise positions predict $K+1$ tokens. Figure~\ref{fig:obsdraft} uses fixed prefixes. For each completed learned draft, we count consecutive matches beyond the first token. Drafts whose anchor or first prediction falls off the committed path contribute zero.

\paragraph{Inference width.}
For the rank-64 adapter trained at $K=7$, increasing inference width from 1 to 7 raises throughput from 175.8 to 281.5 tokens/s (Figure~\ref{fig:sweepwidth}). At $K=9$, throughput peaks at 285.1 tokens/s, up 1.3\% from $K=7$, while the mean live node count rises by 18.8\%.

From $K=9$ to 12, mean acceptance rises from 3.41 to 3.62 extra tokens per draft. Commits per step grow by 1.9\% while step time grows by 4.8\%, lowering throughput to 277.3 tokens/s.

\paragraph{Training width.}
At each inference width from 7 to 12, changing the training width from 7 to 12 shifts throughput by less than 1.2\%. Training with $K=12$ gives 285.8 tokens/s at inference width 10 and 279.7 at width 12. Setting both widths to 15 yields 3.87 accepted extra tokens per draft and 274.9 tokens/s.

\newpage

\subsection{Does a Higher LoRA Rank Help?}

\begin{figure}[!ht]
\centering\includegraphics[width=\columnwidth]{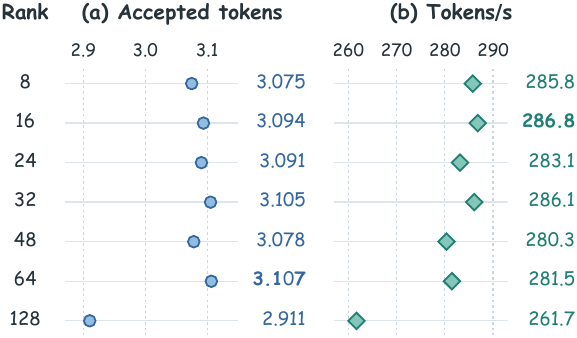}
\caption{LoRA rank on \mbox{Ouro-1.4B} at $K=7$. \textbf{(a)}~Mean extra tokens accepted per completed draft. \textbf{(b)}~Pooled throughput.}
\label{fig:sweeprank}
\end{figure}

We train each adapter on the same trajectories with $K=7$ and LoRA scale $\alpha/\rho=2$. We select checkpoints by the mean number of correct extra tokens on the development set (Appendix~\ref{app:training}). Figure~\ref{fig:sweeprank} compares ranks that improve over initialization on this metric, with inference width fixed at seven.

\paragraph{Acceptance and speed.}
Across the six ranks tested from 8 to 64, mean acceptance varies by only 0.032 extra tokens per draft (3.075--3.107). Rank 64 gives the highest mean. Rank 16 retains 99.6\% of that value with a quarter as many trainable parameters (15.1M vs.\ 60.6M).

Both ranks commit about 1.82 tokens per step. Rank 16 takes 6.35\,ms per step compared with 6.46\,ms at rank 64. It achieves the highest throughput in this sweep at 286.8 tokens/s, 1.9\% above rank 64 (paired 95\% CI $[1.1,2.7]\%$).

\paragraph{Larger adapters.}
Doubling the rank from 64 to 128 reduces commits per step by 3.4\% and increases step time by 3.9\%. Together these changes reduce throughput by 7.0\% to 261.7 tokens/s.

\twocolumn[{
\begin{minipage}{\textwidth}
\captionsetup{type=figure}
\centering\includegraphics[width=.90\textwidth]{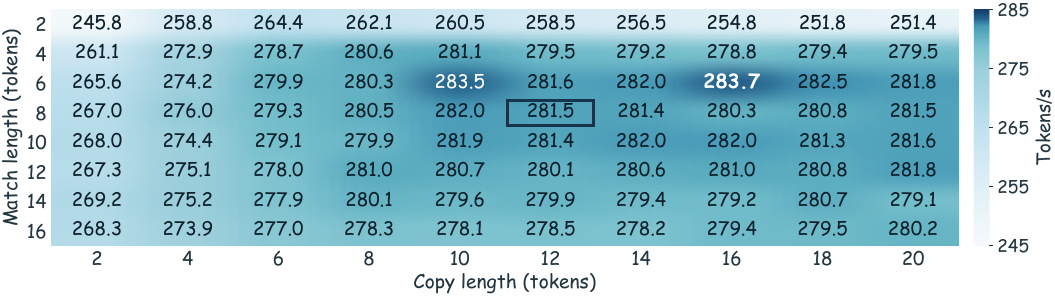}
\caption{Pooled throughput by match and copy length on \mbox{Ouro-1.4B}. The default is boxed and the peak is in bold.}
\label{fig:sweepgrid}
\end{minipage}\par\medskip
\begin{minipage}{\textwidth}
\captionsetup{type=figure}
\centering\includegraphics[width=.90\textwidth]{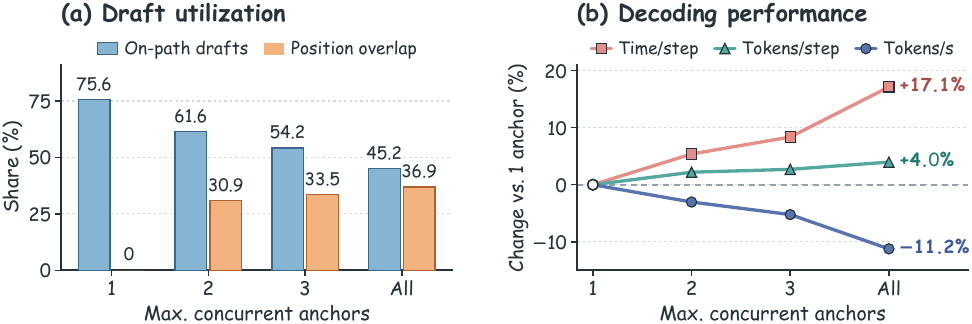}
\caption{Concurrent draft anchors on \mbox{Ouro-1.4B} with up to 128 live nodes. \textbf{(a)}~Share of drafts on the verified path and position overlap among accepted predictions. \textbf{(b)}~Decoding performance relative to one anchor.}
\label{fig:sweepanchors}
\end{minipage}\par\medskip
}]
\subsection{When Do Longer Copies Help?}
\label{app:limits}
Of 80 settings, 20 fall within 1\% of peak throughput, including our default $(m,c)=(8,12)$ (Figure~\ref{fig:sweepgrid}). The fastest pair, $(6,16)$, reaches 283.7 tokens/s, 0.79\% above the default (pointwise paired 95\% CI $[-0.02,+1.55]\%$).

Longer copies can extend the correct prefix (Appendix~\ref{app:copycoverage}), but verification also takes time. With a two-token match, extending the copy from 6 to 20 tokens raises commits per step by 5.5\% and step time by 10.9\%, reducing throughput by 4.9\%. With an eight-token match, commits grow faster than step time (2.6\% vs.\ 1.8\%), raising throughput by 0.8\%.

\paragraph{Why allow 128 live nodes?}
The default tree averages 15.04 live nodes and exceeds 64 on 82 of 319,708 steps. Across limits of 32, 48, 64, 96 and 128, pooled throughput ranges from 280.2 to 282.3 tokens/s.

A larger budget lets long copies enter verification intact. At 32 nodes, the cap shortens or skips 29.4\% of copy attempts. At 64 it affects 46 of 16,660 (0.28\%). At 128 all 16,657 copies fit. On HumanEval, the 32-node limit affects 991 of 2,154 attempts (46.0\%). Raising it to 128 improves HumanEval throughput by 15.2\%, from 506.5 to 583.4 tokens/s. This task accounts for 2.7\% of total decode time at the default.

\newpage
\subsection{Why Use Only One Draft Anchor?}
\label{app:anchors}
Can more anchors put the spare capacity to use? At the same 128-node limit, we allow one, two, three or all eligible anchors in a request to draft in the same forward pass.

\paragraph{Which drafts contribute?}
Moving from one anchor to all eligible anchors produces $2.84\times$ as many completed drafts. For anchors on the committed path, mean acceptance rises from 4.11 to 4.22 extra tokens per draft. The share of drafts with such anchors falls from 75.6\% to 45.2\% (Figure~\ref{fig:sweepanchors}(a)). Across all completed drafts, the mean therefore drops from 3.11 to 1.91.

Even on the committed path, nearby anchors can predict the same position. With all anchors enabled, 534,740 accepted extra predictions cover 337,438 distinct output positions. Thus 36.9\% duplicate a position covered by another draft. Coverage grows by just 10.0\% over one anchor.

\paragraph{Cost per step.}
Each active draft adds seven noise rows. Moving from one anchor to all raises the mean number of noise rows per step from 4.70 to 14.29. Commits per step rise by 4.0\% but step time grows by 17.1\%, reducing throughput by 11.2\% (Figure~\ref{fig:sweepanchors}(b)). One anchor leads on every task. Pooled throughput falls from 281.5 tokens/s with one to 273.0 with two, 266.8 with three and 249.8 with all.

\clearpage
\section{Decoder and Training Details}
\label{app:training}

\subsection{Greedy Decoding}
The root is the last committed token. One step can emit several tokens if successive roots have already reached full depth (Algorithm~\ref{alg:decode}).

\begin{algorithm}[ht]
\caption{Greedy LoopFlash decoding for one request}
\label{alg:decode}
\begin{algorithmic}[1]
\REQUIRE Prompt, stopping rule, depths $d$ and $R$, $K$ noise positions, match and copy lengths $(m,c)$
\STATE Prefill the prompt and emit the first token as root.
\WHILE{generation has not stopped}
  \IF{a fresh anchor $a$ receives the draft slot}
    \STATE Find the latest $m$-token match with $c$ successors.
    \IF{a nonempty copied prefix fits}
      \STATE Attach the longest such prefix below $a$.
    \ELSE
      \STATE Assign $K$ noise rows if feedback permits.
    \ENDIF
  \ENDIF
  \STATE Advance live nodes and noise rows by one step.
  \IF{a learned draft reaches depth $d$}
    \STATE Attach its token IDs and release its noise states.
  \ENDIF
  \STATE Merge native proposals and apply R8 pruning if due.
  \WHILE{the root has depth $R$}
    \STATE Emit the root's greedy prediction $y$.
    \STATE \textbf{if} the stopping rule is met \textbf{then return}
    \STATE Promote child $y$ or create it at depth zero.
    \STATE Keep only the new root and its subtree.
  \ENDWHILE
  \STATE Admit new nodes, then resolve handoffs on Ouro.
\ENDWHILE
\end{algorithmic}
\end{algorithm}

\paragraph{Admission.}
We merge proposals with the same parent and token ID. We keep survivors and fill free slots by position, then creation order. The 128-node limit includes the root but excludes noise and padding.

Each request has one draft slot. A fresh root or native child needs $K+1$ positions left to use it. Self-drafting takes two steps, each spanning one loop on Ouro and two on Raven and \mbox{Huginn-0125} (Table~\ref{tab:config}).

\paragraph{Ouro handoff.}
When R2 revises R1, the original child keeps drafting unless an eligible R2 child is admitted at depth zero. A handoff frees only the original child's noise states. Both children remain candidates.

A new anchor may already conflict with an ancestor's R2 prediction. On a history miss we pass its unused noise IDs to the first eligible native leaf that follows the R2 branch and also misses. If none qualifies, we skip this draft.

\paragraph{R8 pruning.}
On 32-loop models, each parent checks its children at R8. We prune a conflicting child if a learned draft proposed it or it lies at least two tokens ahead of the root.

\paragraph{Greedy equivalence.}
Assume identical initial states, arithmetic and tie breaking. Ordinary nodes use frozen weights and attend only to their own causal paths. By induction over layers and loops, each has the AR state for its path.

Prefill emits the first AR token. Given an AR prefix, the root predicts the next AR token even if pruning removed the matching child. Promoting or recreating that child preserves the invariant. Appendix~\ref{app:generation} examines finite precision.

\begin{table*}[!t]
\caption{LoopFlash decoding settings, timed output token counts and LoRA training details by model.}
\label{tab:config}
\centering\small
\setlength{\tabcolsep}{3pt}\renewcommand{\arraystretch}{1.08}
\begin{tabular*}{\linewidth}{@{\extracolsep{\fill}}lccccc@{}}
\toprule
Setting & Ouro-1.4B & Ouro-2.6B & Raven-Llama-3.2 & Raven-OLMo-2 & Huginn-0125\\
\midrule
Native readouts & R1, R2 & R1, R2 & R4, R8 & R4, R8 & R4, R8\\
Draft readout & R2 & R2 & R4 & R4 & R4\\
Feedback & Handoff & Handoff & Pruning & Pruning & Pruning\\
Full verification & R4 & R4 & R32 & R32 & R32\\
Match / copy length & 8/12 & 8/12 & 12/20 & 12/20 & 12/20\\
Timed output tokens & 581,054 & 526,877 & 653,072 & 685,137 & 630,876\\
\midrule
Trainable parameters (M) & 60.6 & 121.1 & 34.3 & 37.1 & 50.2\\
Training trajectories & 7,478 & 7,465 & 7,897 & 7,798 & 7,415\\
Development trajectories & 226 & 227 & 240 & 236 & 218\\
Held-out trajectories & 223 & 226 & 240 & 234 & 222\\
Workers & 4 & 4 & 6 & 8 & 8\\
Updates per epoch & 1,870 & 1,867 & 1,317 & 975 & 927\\
Last epoch & 23 & 28 & 13 & 16 & 24\\
Selected epoch & 23 & 24 & 13 & 16 & 23\\
Mean correct extra tokens (dev.) & 4.24 & 4.54 & 4.18 & 4.27 & 3.10\\
\bottomrule
\end{tabular*}
\end{table*}

\subsection{Learning from the Full-Depth Target}
\paragraph{Sampling and splits.}
Our pool contains 2,000 training prompts each from GSM8K, MATH and Code Alpaca, 1,000 from UltraChat and 75 per BBH task~\citep{gsm,mathtrain,bbh,codealpaca,ultrachat}. We split a separate pool by domain for development and held-out evaluation. We remove evaluation questions after normalizing case and whitespace. We verify by task and item ID that none of the 540 BBH evaluation items appears in any split.

We keep each target's greedy completions of 32--256 tokens (at most 1,024 with the prompt). We sample 16 distinct anchors uniformly per completion each epoch, regardless of history matches.

\paragraph{Supervision.}
One causal pass supplies full-depth targets for all 16 anchors. At each depth the draft reads cached keys and values only before $t$. It processes $x_t$ with $K=7$ independent uniform noise tokens, so $\epsilon_1$ predicts $x_{t+2}$ without seeing $x_{t+1}$. We use FP32 softmax and average the loss on noise positions (Equation~\eqref{eq:loss}) over anchors.

\paragraph{Adapters.}
We use $\rho=64$, $\alpha=128$, $V_{ij}\sim\mathcal N(0,1/n)$ and $U=0$ at initialization (input width $n$, seed 48231). We adapt all attention and feed-forward projections. On Raven and \mbox{Huginn-0125}, these include fused QKV and gate/up matrices in all three stages. We also adapt the projection combining prelude and recurrent states.

\paragraph{Optimization and selection.}
We batch by length after shuffling, repeating examples to fill the last batch. Each worker takes one trajectory per update. AdamW uses FP32 master weights, $\beta=(0.9,0.95)$, weight decay 0.01 and gradient clipping at unit norm.

We select the epoch with the highest mean \mbox{$\max(L-1,0)$} on fixed development anchors and noise IDs. We assess draft quality on held-out anchors (Appendix~\ref{app:depth}).

\paragraph{Learning rate and stopping.}
The initial development score sets the reference. Gains of at least $\delta$ update it and reset patience. Otherwise we halve the rate (floor $1/8$ of the initial rate) and stop after $p$ such epochs in a row.

We start at $2\times10^{-4}$ and set $(\delta,p)$ to $(0.025,5)$ on Ouro and $(0.05,4)$ on \mbox{Raven-OLMo-2} and \mbox{Huginn-0125}. \mbox{Raven-Llama-3.2} uses one-cycle schedules peaking at $4\times10^{-4}$, $10^{-4}$ and $10^{-4}$ for epochs 1--3, 4--5 and 6--7. At epoch 8 we switch to $5\times10^{-5}$ and $(0.05,3)$ using the epoch 7 score as reference. We retain the adapter and reset AdamW at each stage.

\section{Evaluation Protocol}
\label{app:protocol}
\subsection{Matched Requests and Speedups}
All seven methods in Table~\ref{tab:main} receive the same input tokens and generate the same number of tokens for each request. The 2,901 requests per model include 20 from each of 27 BBH tasks and 378 EvalPlus prompts for MBPP+.

The reference decoder stops at EOS, a stop string or the token limit. We use LoopSkim with its learned head on Ouro and Raven-Llama-3.2, and LoopSpec on Raven-OLMo-2 and \mbox{Huginn-0125}. All methods match this length even if they reach EOS earlier.

For request $i$ in task $j$, we time scheduling, drafting and verification for the $n_{ij}$ tokens after prefill emits the first token (Table~\ref{tab:config}). With decode time $t^m_{ij}$ for method $m$, its throughput and speedup over baseline $b$ are
\begin{equation}
 T^m_j=\frac{\sum_i n_{ij}}{\sum_i t^m_{ij}},\qquad
 r_j(m,b)=\frac{T^m_j}{T^b_j}=\frac{\sum_i t^b_{ij}}{\sum_i t^m_{ij}}.
  \label{eq:task}
\end{equation}

\paragraph{Aggregating speedups.}
Figure~\ref{fig:teaser}(b,~c) and Table~\ref{tab:main} report the geometric mean of speedups over LoopSpec, giving each task equal weight. Table~\ref{tab:main} uses the same rule for AR. We also compute the request-weighted arithmetic mean and the ratio of pooled throughputs. Pooled throughput is total timed tokens divided by total decode time across tasks.

On \mbox{Ouro-1.4B}, these three summaries give LoopFlash $2.03\times$, $1.91\times$ and $1.86\times$ over LoopSpec, respectively. By Equation~\eqref{eq:task}, pooling weights each ratio by the task's share of LoopFlash decode time. MATH500 accounts for 17.2\% of requests but 52.4\% of that time (1,073.86 of 2,050.15 seconds).

LoopFlash ranks first on each of the five models under all three measures. Appendix~\ref{app:generation-speed} also compares matched lengths with natural stopping.

\paragraph{Paired bootstrap.}
We resample requests with replacement within each task, keeping the same draws across methods. For Table~\ref{tab:main}, we recompute task speedups over AR and their geometric mean in 2,000 replicates. The standard error is the sample standard deviation across replicates.

Tables~\ref{tab:skim_ci}, \ref{tab:skim-runtime} and~\ref{tab:skim-bbh} report the 2.5th and 97.5th percentiles of gains across 10,000 replicates (seed 20261215). For Table~\ref{tab:skim-bbh} we also pair request IDs across models. The intervals capture variation in the request mix at fixed checkpoints, settings and timings.

\subsection{Implementations and Numerical Precision}
\label{app:implementations}
We adopt a common configuration across tasks and models with the same recurrent depth. Throughput measurements on the evaluation workloads inform our copy and feedback policies (Appendix~\ref{app:pruning}). Both Ouro models share an 8/12 copy policy with anchor handoff, while all three 32-loop models share a 12/20 policy with extended pruning. These choices favor simplicity and consistency across models, even when model-specific alternatives yield slightly higher throughput (Appendices~\ref{app:feedback} and~\ref{app:sensitivity}).

\paragraph{AR and LoopSpec.}
Both use SGLang~\citep{sglang}. AR replays a single-token CUDA graph. LoopSpec selects a graph by batch width and stores candidate states in indexed GPU slots.

\paragraph{LoopAhead.}
On Raven we use the authors' R4/R8 executor and heads. LAD adds up to three tokens on Ouro and two on the 32-loop models. On Ouro and \mbox{Huginn-0125} it uses a separate CUDA graph and a request-specific vocabulary. We reuse the \mbox{Ouro-1.4B} head, train one for \mbox{Ouro-2.6B} and train the \mbox{Huginn-0125} R4 head for three epochs on 7,415 prompts.

\paragraph{Baseline tuning.}
On each 32-loop model, we tune CopyLoop, LoopFill and LoopSkim on the same 40 development prompts, eight per domain. We run each method's variants on one GPU and select the one with the highest geometric mean throughput across domains.

We use the released CopyLoop decoder with R1 screening and up to six copies on Ouro. We test ten settings per 32-loop model and select up to eight copies with R4 screening on Raven and R8 on \mbox{Huginn-0125}. No run overflows or falls back to eager execution.

We reproduce LoopFill and LoopSkim from their papers. LoopFill uses CUDA graphs and indexes prior outputs by task and GPU. We use 16 draft nodes on Ouro. On 32-loop models we fix R4/R8/R32 checks, compare two suffix indexes at 16 nodes and test the faster one at 32 and 64. We select 32 on Raven and 64 on \mbox{Huginn-0125}.

LoopSkim runs its learned head and verifier in one CUDA graph. We test three variants on each 32-loop model. The fastest moves states within the graph, fuses KV slot updates and caps attention splits at four. Checks occur at R2/R4/R8/R16/R32 on Raven and R8/R16/R32 on \mbox{Huginn-0125}. We train each head for 16,000 updates. For BBH, Table~\ref{tab:main} uses a head trained without BBH (Appendix~\ref{app:skim-training}).

\paragraph{LoopFlash.}
Our SGLang executor indexes candidate states by slot, reserves branches by row and shares prefix KV at each depth. On the 32-loop models, we also overlap branch reclamation with GPU readout, rotate upload buffers and use blocked BF16 projections for narrow batches. With routing and attention kernels fixed, the final optimizations raise pooled throughput by 0.84\% on \mbox{Ouro-1.4B}, 0.58\% on \mbox{Ouro-2.6B}, 5.38\% on Raven-Llama-3.2, 3.66\% on \mbox{Raven-OLMo-2} and 3.28\% on \mbox{Huginn-0125}. Appendix~\ref{app:skim-runtime} reports geometric means for the same runs.

\paragraph{Numerical precision.}
On 32-loop models we initialize states by absolute position (seed 1234). Greedy equivalence assumes identical arithmetic and tie breaking (Appendix~\ref{app:training}). In BF16, batch shape can affect rounding and reverse near ties. Appendix~\ref{app:generation} compares BF16 task scores and checks token agreement in FP32.

\subsection{Verification Work per Committed Token}
\label{app:replay}

\paragraph{Ideal schedules.}
We replay 24 steps of each schedule in Figure~\ref{fig:ideal} on the CPU, supplying the correct token for every prediction. A nonrepeating sequence forces misses and a periodic one supplies full copies. We record rows per step and count commits after the initial anchor.

LoopAhead extends a native proposal with three LAD predictions. CopyLoop starts the anchor and six copies together. On a LoopFlash miss, the anchor enters verification at step~1, its first successor at step~2 and the next seven at step~3. The last successor proposes the next anchor after one loop. Once the pipeline fills, commits repeat in groups of $1,1,7$. On a full hit, the anchor and twelve copies start together, giving 13 commits per step.

\paragraph{Ordinary nodes.}
Each commit after prefill requires $H$ advances of its parent. Since each parent commits at most once, these sets of advances are disjoint. Equation~\eqref{eq:work} counts the remaining advances on pruned branches and unfinished tails as $U_{\rm extra}$. One advance spans one loop on Ouro and two on the 32-loop models.

With perfect proposals only a bounded tail remains unfinished, so $U_{\rm extra}/S$ vanishes as $S$ grows. On repeated misses, LoopFlash advances 10, 10 and 16 ordinary rows in successive steps, totaling 36 advances for nine commits. Full hits give 52 advances for 13 commits per step. Both routes average four advances per commit.

\paragraph{Rows per commit.}
At step $s$, let $D_s$ count active learned drafts across requests and $Z_s$ count padding rows. The recurrent block processes $P_s=N_s+KD_s+Z_s$ rows. Averaging and applying Equation~\eqref{eq:work} gives
\begin{equation}
 \frac{\overline P}{\overline C}
 = H+\frac{U_{\rm extra}/S+K\overline D+\overline Z}{\overline C}.
 \label{eq:batchrows}
\end{equation}
On misses the seven noise positions run twice per nine commits. Before padding this gives $4+14/9\approx5.56$ rows per commit, compared with four on full hits.

\paragraph{When does row count matter?}
A projection reads $w$ bytes of weights and performs $f$ operations per row. With bandwidth $\beta$ and peak compute rate $\pi$, the roofline lower bound on time is $\max(w/\beta,fP_s/\pi)$~\citep{roofline}. Only the compute term grows with row count. If step time scales with $P_s$, throughput scales with $\overline C/\overline P$ (Equation~\eqref{eq:throughput}). Appendix~\ref{app:cost} measures rows and step time under continuous batching.

\subsection{Throughput and Token Attribution}
\paragraph{Comparing methods per loop.}
Figure~\ref{fig:teaser}(b) uses the same 2,901 requests and timings as Table~\ref{tab:main} on \mbox{Raven-OLMo-2}. A scheduling step spans one loop for LoopFill, four for CopyLoop and two for the other four methods. We count each pass through the shared block once, regardless of how many candidates it advances (Appendix~\ref{app:skim-throughput}).

For each benchmark, we divide total commits after prefill by the number of loops and the number of loops by total decode time. Decode time includes scheduling, drafting and verification. The vertical axis therefore reflects how often the decoder invokes the coda as well as how many candidates it advances at once (Appendix~\ref{app:skim-cost}).

We normalize both rates to \mbox{LoopSpec} on each benchmark and take their geometric means across the five benchmarks. Their product gives the speedup in Figure~\ref{fig:teaser}(c). Dashed curves mark $1.5\times$ and $2\times$ speedups.

\mbox{LoopSkim} commits the most tokens per loop, while \mbox{LoopAhead} runs the most loops per second. Relative to \mbox{LoopSpec}, \mbox{LoopFlash} commits 91.8\% more tokens per loop and runs 31.1\% more loops per second, yielding the largest speedup ($2.51\times$).

\paragraph{Token attribution.}
Figure~\ref{fig:sources} counts each committed token once, even when several drafts predict it (Appendix~\ref{app:anchors}). We credit the source that first created the edge or the verifier if no candidate matched. On \mbox{Ouro-1.4B}, native proposals and verifier corrections together account for 192,364 of 581,054 commits (33.1\%). We check that the six source counts sum to each request's decode length.

\paragraph{Replay checks.}
For Figure~\ref{fig:sources}, replay reproduces the output tokens and step counts of Table~\ref{tab:main} on all 11,604 requests across the four models shown. Pooled LoopFlash throughput on \mbox{Ouro-1.4B} is 283.42 tokens/s in the main run and 283.62 tokens/s in the separate ablation used in Sections~\ref{sec:routes} and~\ref{sec:ablate}.

\newpage
\section{Concurrent Work}
\label{app:concurrent}
Three concurrent studies on multi-token drafting for looped language models appeared on arXiv in late November and early December 2026.
Floodgates~\citep{floodgates} and LoopMax~\citep{loopmax} both reuse the final loop's prefix KV cache for shallow drafting. Floodgates alternates between drafting a block and verifying it at full depth. LoopMax uses a shallow check to decide whether to draft another block, then verifies the accumulated blocks together. LoopFlash can draft from an unverified candidate in the same batch that advances its ancestors toward full depth.

LoopD~\citep{loopd} also overlaps drafting and verification, predicting each block from masked positions in a single adapted loop. LoopFlash first checks for an exact suffix match at each eligible anchor. A match lets LoopFlash skip learned drafting and start verifying the copied continuation alongside the anchor. On a miss, LoopFlash refines temporary noise states over multiple shallow loops. In one parallel readout, the anchor predicts the first token and the LoRA-adapted noise positions predict the rest. Both routes extend the same candidate tree, where intermediate predictions guide branch selection.

We further investigate what makes multi-token drafts effective. We show how additional shallow loops can correct early prediction errors and recover subsequent tokens that were already correctly predicted. We also examine how self-drafting and history reuse contribute to generation across tasks, and how intermediate predictions guide the allocation of computation across candidate branches.

Our analysis connects draft length, prefix accuracy, and verification cost to decoding throughput. Complementing our evaluation across five looped language models, we systematically study the trade-off between draft quality and computational cost, and show how the fastest drafting depth changes with concurrency under continuous batching on \mbox{Ouro-1.4B}.
\end{document}